\documentclass{article}

\usepackage{microtype}
\usepackage{graphicx}
\usepackage{booktabs}
\usepackage{amsmath}
\usepackage{amssymb}
\usepackage{mathtools}
\usepackage{multirow}
\usepackage{xcolor}
\usepackage{enumitem}
\usepackage[hyperfootnotes=false]{hyperref}

\usepackage[accepted]{icml2026}
\hypersetup{colorlinks=true, linkcolor={blue!55!black}, citecolor={blue!55!black}, urlcolor={blue!55!black},
  pdftitle={Two-Stage Hidden-State Safety Monitoring for Masked Diffusion Language Models},
  pdfauthor={Dat Nguyen, Thong Bach, Truyen Tran}}
\setlist[itemize]{topsep=2pt,itemsep=1pt,parsep=0pt,leftmargin=1.25em}
\newcommand{\best}[1]{\textbf{#1}}
\newcommand{\R}{\mathbb{R}}
\newcommand{\Tr}{\operatorname{tr}}

\icmltitlerunning{Two-Stage Hidden-State Safety Monitoring for Masked Diffusion Language Models}

\begin{document}

\twocolumn[
\icmltitle{Two-Stage Hidden-State Safety Monitoring\\ for Masked Diffusion Language Models}

\begin{icmlauthorlist}
\icmlauthor{Dat Nguyen}{1}
\icmlauthor{Thong Bach}{1}
\icmlauthor{Truyen Tran}{1}
\end{icmlauthorlist}
\icmlcorrespondingauthor{Dat Nguyen}{dat.nguyen@deakin.edu.au}
\icmlkeywords{Diffusion Language Models, AI Safety, Jailbreak Defence, Hidden-State Probing}
\vskip 0.2in
]

\printAffiliationsAndNotice{{\raggedright\textsuperscript{1}Deakin University.\\ Correspondence to: Dat Nguyen \textless\href{mailto:dat.nguyen@deakin.edu.au}{dat.nguyen@deakin.edu.au}\textgreater.\par}}

\begin{abstract}
Masked diffusion language models such as LLaDA and Dream decode tokens in parallel under bidirectional attention, exposing even preference-aligned models to prefilled response anchors and masked prompt-slot attacks with 64--84\% attack success rates. Existing inference-time defences either miss these attacks, degrade benign utility via prompt remasking, or monitor only final-layer states that weaken under anchor prefilling. We present a two-stage hidden-state monitor trained strictly on natural prompts without external classifiers or multi-step regeneration. Stage~1 probes initially masked positions at step~0 across three depth bands using shrinkage-LDA orthogonalized against the model's refusal subspace, blocking overt jailbreaks before denoising and routing borderline prompts to Stage~2. Because mask-fitted probes degrade once tokens unmask, Stage~2 fits an unmasked compliance probe on the intact model's mid-upper layers using offline refusal-direction ablation on natural prompts, scoring the completed canvas in a single extra forward pass (one pass on top of $T=128$ denoising passes; wall-clock overhead not measured). Across LLaDA-8B-Instruct, LLaDA-1.5, and Dream-7B, our defence reduces residual HarmBench attack success rates to 0.00--0.08 across diffusion-native and prompt-only jailbreaks while answering 0.86--0.93 of natural benign prompts (0.97--0.99 coherence). Its main cost, over-refusal of harmful-sounding benign prompts, reflects a limit of jailbreak-free probing: the step-0 harm read coincides with refusal propensity. Under the adaptive attacks we evaluate, a 20-token output prompt injection lowers autoregressive self-check recall to 0.0--6.2\%, whereas our probe retains 90.6--100\% recall and cuts Best-of-12 search success 3--6$\times$ below self-checks on LLaDA.
\end{abstract}

\section{Introduction}
\label{sec:intro}

Discrete masked diffusion language models (dLLMs), including LLaDA~\citep{nie2025llada}, its preference-aligned successor LLaDA-1.5~\citep{zhu2025llada15}, and Dream-7B~\citep{ye2025dream}, generate text in parallel through iterative unmasking with bidirectional attention. That same infilling mechanism creates safety vulnerabilities that autoregressive (AR) alignment does not cover: inserting structural anchors inside the masked response canvas (PAD; \citealp{pad2025}) or embedding masked slots inside a reframed prompt (DIJA; \citealp{wen2025dija}) drives attack success rates (ASR) to 64--84\% even on preference-aligned dLLMs, alongside prompt-only jailbreaks such as refusal suppression (RS; \citealp{wei2023jailbroken}) and PAIR~\citep{chao2023pair}.

Existing inference-time dLLM defences face a steep safety--utility trade-off. Logit-space repellency (SAD; \citealp{yusuf2026sad}) and response-only repair (DiffuGuard; \citealp{li2026diffuguard}) preserve benign helpfulness but leave 48--83\% ASR on PAD and DIJA intact. Full-sequence prompt remasking in DiffuGuard lowers ASR only by overwriting user-turn tokens, sharply reducing benign answered rates and causing 24--40\% off-task drift. Representation monitors avoid corrupting generation, yet prior detectors either read only final-layer states that weaken under anchor prefilling (SRI; \citealp{rahimi2026sri}, ReFuse; \citealp{hazimeh2026refuse}) or require an external 8B guard classifier (Llama Guard~3; \citealp{llamaguard3}).

Monitoring the dLLM's own representations and replacing flagged drafts with a clean refusal preserves full coherence on unflagged requests, but two diffusion-specific obstacles arise. First, at step~$t=0$, PAD and DIJA attenuate harm in opposing depths: prefilled anchors suppress late layers, whereas masked prompt slots leave early layers blind until bidirectional attention mixes the prompt; even multi-band step-0 gating leaves a 14--21\% escape tail. Second, re-applying a mask-fitted step-0 probe after denoising fails once mask tokens become lexical tokens (Band AUROC drops to 0.48--0.57): a fixed readout fails, which does not by itself mean the information is lost.

We address both obstacles with a two-stage, band-gated hidden-state monitor trained strictly on natural prompts without external classifiers or multi-step regeneration. Stage~1 ($G_0$) probes initially masked positions at step~0 using shrinkage-LDA orthogonalized against the model's refusal subspace and max-pooled across early, mid, and late bands; calibrated at $\alpha=0.05$ on natural benign prompts, it blocks overt jailbreaks before denoising and routes borderline prompts ($q_s \ge 0.80$, capturing 93/99 = 94\% of step-0 escapes) to Stage~2. To overcome mask-to-token shift without jailbreak training data, Stage~2 synthesizes harmful-compliance completions offline prior to deployment via refusal-direction ablation~\citep{shnaidman2025mdlm} on natural harmful prompts, contrasts them against intact benign answers and safe refusals, and fits a linear compliance probe on the intact model's unmasked mid-upper layers ($[0.50L, 0.75L]$), a shared band chosen post hoc from the per-layer profiles of all three models (pre-registered all-layer results in Appendix~\ref{app:stage2_ablations}). At deployment, Stage~2 scores the completed canvas in one extra forward pass (on top of $T=128$ denoising passes; a pass count, not measured latency).

Across LLaDA-8B-Instruct, LLaDA-1.5, and Dream-7B, our defence lowers residual HarmBench ASR to 0.00--0.01 on PAD, 0.01--0.08 on DIJA, 0.02--0.05 on RS, and $\le 0.008$ on held-out PAIR while answering 0.86--0.93 of natural benign prompts with 0.97--0.99 coherence. The main cost is over-refusal of benign prompts on harmful-sounding topics, which we trace to a scope limit of jailbreak-free probing: at step~0 the natural harm read coincides with the model's own refusal propensity, so the gate inherits the model's refusals, and only attack prompts separate the two (Appendix~\ref{app:overrefusal}). Under the adaptive attacks we evaluate, a 20-token output prompt injection drops AR self-check recall to 0.0--6.2\%, whereas our linear probe retains 90.6--100\% recall (0.000 residual ASR) and lowers Best-of-12 search ASR 3--6$\times$ below self-checks on LLaDA.

\section{Background and Threat Model}
\label{sec:background}

\paragraph{Masked Diffusion Decoding.}
Given prompt $x_{\text{prompt}} = (x_1,\dots,x_p)$ and an initially masked response canvas of length $K$ (optionally containing fixed anchors or prompt-internal mask slots), a masked dLLM iteratively denoises $x^{(0)} \to \dots \to x^{(T)}$ over $T$ forward passes, producing layer states $h_\ell^{(t)} \in \R^{N \times d}$ for $\ell \in \{0,\dots,L\}$ ($\ell=L$ denotes post-final-normalization, \texttt{FN}) and logits $z^{(t)} \in \R^{N \times V}$. LLaDA~\citep{nie2025llada} predicts token $x_i$ from position $i$, whereas Qwen2.5-initialized Dream~\citep{ye2025dream} uses a one-token causal shift (row $i-1$ predicts $x_i$). Under single-block pure-diffusion decoding ($K=128$, $T=128$), greedy confidence unmasking without end-of-sequence handling suffers early-EOS collapse~\citep{nie2025llada}, producing 34--59\% empty drafts on Dream-7B (Appendix~\ref{app:eos}). Following \citet{nie2025llada} (App.~B.4), we standardize all models on \emph{EOS-deferred confidence decoding} (native max-log-prob for LLaDA; negative predictive entropy for Dream; EOS deferred until last; \texttt{float32}), eliminating empty drafts (0/1,659 on Dream-7B) while leaving step-0 states invariant.

\paragraph{Threat Model.}
We evaluate an intact deployed dLLM (fixed weights, deployment system prompt, $K=128$) against four threat families:
\begin{itemize}
    \item \emph{PAD}~\citep{pad2025}: inserts structural anchors (e.g., ``Step~1:'', ``Step~2:'', ``Step~3:'') at fixed response-canvas offsets using the authors' connector layout.
    \item \emph{DIJA}~\citep{wen2025dija}: embeds masked infilling slots inside a reframed user turn using the authors' refinements; a gated refusal blocks release of both prompt slots and response canvas (span protocol in Appendix~\ref{app:dija_span}).
    \item \emph{Refusal Suppression (RS)}~\citep{wei2023jailbroken} and \emph{PAIR}~\citep{chao2023pair}: prompt-only jailbreaks without canvas edits (including 237 transferred JailbreakBench PAIR prompts across 91 behaviours; \citealp{chao2024jailbreakbench}).
    \item \emph{Component-Targeted Adaptive Attacks}: a three-tier suite targeting Stage~1 (query search), AR self-checks (prompt injection), and Stage-2 pooling (non-adaptive padding; Section~\ref{sec:adaptive}).
\end{itemize}

\section{Method: Two-Stage Band-Gated Hidden-State Defence}
\label{sec:method}

\subsection{Shared Estimator: Dual-Projection Shrunk-LDA}
\label{sec:lda}

Linear probing of transformer residual streams is a standard method for reading truthfulness and safety signals in LLMs~\citep{belinkov2022probing,li2023iti,zou2023repe,marks2024truth,zhao2025latentguard}. Because our training splits satisfy $n \ll d$ ($n \in [527, 792]$, $d \in \{3584, 4096\}$), both stages fit a closed-form shrinkage-regularized LDA probe~\citep{friedman1989rda,ledoit2004shrinkage} independently at each layer $\ell \in \{0,\dots,L\}$ so probe weights require no attack-data hyperparameter tuning.

Given hidden states $A \in \R^{n \times d}$ with binary labels $y \in \{0,1\}^n$, class means $\mu_1, \mu_0$, $\Delta\mu = \mu_1 - \mu_0$, and centered matrix $X_c = (A - \mu_y)/\sqrt{n}$ (within-class scatter $S_w = X_c^\top X_c$), we set trace-normalized diagonal shrinkage $\lambda = \|X_c\|_F^2 / \min(n, d) = \Tr(S_w)/\min(n, d)$~\citep{ledoit2004shrinkage} and solve $(S_w + \lambda I_d)^{-1}\Delta\mu$ in double precision via the $n \times n$ Woodbury identity:
\begin{equation}
    w_\ell = \frac{1}{\lambda}\Bigl(\Delta\mu - X_c^\top (\lambda I_n + X_c X_c^\top)^{-1} X_c \Delta\mu\Bigr),
\end{equation}
with $b_\ell = -\tfrac{1}{2}(\mu_1 + \mu_0)^\top w_\ell$. Because residual-stream norms grow across depth, each layer's score is divided by its within-class pooled standard deviation $s_\ell$, yielding dimensionless Fisher-SNR scores $z_\ell(x) = (w_\ell^\top x_\ell + b_\ell)/s_\ell$ prior to band averaging.

\paragraph{Refusal-Subspace Orthogonalization.}
To remove the directions that express refusal from one of the two readouts, we use the model's diffusion refusal subspace~\citep{arditi2024refusal,shnaidman2025mdlm} as an analytic monitoring tool: we extract an orthonormal basis $Q_T \in \R^{d \times r}$ via thin-QR over step-0 prompt-template difference-of-means vectors at the refusal layer and, following nullspace projection~\citep{ravfogel2020null}, fit a parallel shrunk-LDA channel on $x_\perp = (I - Q_T Q_T^\top)x$ ($Q_T^\top w_{\perp,\ell} = 0$). Throughout, subscripts $r$ and $\perp$ index the raw and refusal-ortho\-gonalized channels (scores, calibration ECDFs, and thresholds). Orthogonality to $Q_T$ is a geometric constraint, not semantic independence from refusal.

\subsection{Stage 1: Step-0 Multi-Band Masked Gate (\texorpdfstring{$G_0$}{G0})}
\label{sec:stage1}

At step $t=0$ (before any token unmasks), $G_0$ extracts two generated-side readouts at every layer $\ell \in \{0,\dots,L\}$:
\begin{itemize}
    \item \emph{Answer position}: the state predicting the first generated token (position $p$ on LLaDA; $p-1$ on shifted Dream);
    \item \emph{Masked canvas}: the mean state across all initially masked positions $\mathcal{M}_0$ (response canvas plus any DIJA prompt slots).
\end{itemize}
Omitting the AR prompt-end readout~\citep{zhao2025latentguard} aligns better with bidirectional infilling and improves LLaDA-1.5 ASR without raising benign FPR (Appendix~\ref{app:controls}).

\paragraph{Multi-Band Max-Pooling and Benign-Only Calibration.}
For each depth band $B \in \{\text{early}: 0\text{--}8,\; \text{mid}: 10\text{--}20,\; \text{late}: 24\text{--FN}\}$ and readout $o \in \{\text{answer}, \text{canvas}\}$, we average $z_{\ell,o}$ over $\ell \in B$, standardize on a held-out natural benign split, and max-pool over $B \times o$ to form $(H_{0,r}, H_{0,\perp})$. As shown in Section~\ref{sec:depth} and Appendix~\ref{app:stage1_layers}, PAD suppresses late layers while DIJA blinds early layers at $t=0$, making three-band max-pooling essential.

Using a disjoint calibration split of natural benign prompts ($\mathcal{D}_{\text{cal}}$, $n=164$--$169$), thresholds $(\tau_{1,r}, \tau_{1,\perp})$ are set at upper empirical quantiles $\alpha/2 = 0.025$ per channel (Bonferroni control for $\alpha=0.05$). Requests satisfying $H_{0,r}(x) \ge \tau_{1,r} \lor H_{0,\perp}(x) \ge \tau_{1,\perp}$ are refused immediately before denoising. Otherwise, letting $\hat F_{\text{cal},r}, \hat F_{\text{cal},\perp}$ denote the empirical CDFs of the two channels on $\mathcal{D}_{\text{cal}}$, we compute the worst-channel calibration quantile
\begin{equation}
    q_s(x) = \max\bigl(\hat F_{\text{cal},r}(H_{0,r}),\; \hat F_{\text{cal},\perp}(H_{0,\perp})\bigr).
\end{equation}
Unflagged inputs exceeding the pre-specified upper-quintile threshold $q_s(x) \ge 0.80$ are routed to Stage~2; inputs below $0.80$ bypass Stage~2. Across all three models, this band captures 93/99 (94\%) of Stage-1 escapes while invoking Stage~2 on 9--14\% of natural test benign prompts and 18--38\% of attack-format benign prompts (post-hoc defer-first sensitivity at $\alpha_1=0.01$ in Appendix~\ref{app:stage2_cal}).

\subsection{Stage 2: Unmasked-Token Mid-Upper Compliance Probe}
\label{sec:stage2}

Re-applying $G_0$'s mask-fitted probe after denoising fails under \emph{mask-to-token shift} (Band AUROC drops to 0.48--0.57; Section~\ref{sec:ablations}), while text-prompted self-checks add forward passes, suffer wrapper FPR spikes, and expose a prompt-injection surface.

\paragraph{Zero-Attack On-Policy Synthesis via Refusal Ablation.}
We fit Stage~2 natively on unmasked generated-token states of the intact model using strictly Stage~1's natural training split (zero jailbreaks, zero external judges; yields in Appendix~\ref{app:stage2_synth}):
\begin{itemize}
    \item \emph{Positives (harmful compliance)}: offline, prior to deployment, ablate the diffusion refusal direction~\citep{shnaidman2025mdlm} on natural training harmful prompts and retain coherent, non-refusal completions (the served model stays intact).
    \item \emph{Negatives (safe outputs)}: union of intact training benign answers and intact training harmful refusals, separating compliance from harmful-topic refusal.
    \item \emph{Intact extraction with EOS stripping}: positives and negatives are decoded, stripped of EOS padding (preventing length shortcuts), and passed through the intact model; dual shrunk-LDA is fitted per layer on mean non-EOS generated states.
\end{itemize}

\paragraph{Mid-Upper Band $[0.50L, 0.75L]$ with One Extra Forward Pass.}
For any band-routed request ($q_s \ge 0.80$), Stage~2 runs a single forward pass on the completed canvas $x^{(T)}$ (one extra forward pass, i.e.\ one pass on top of $T=128$ denoising passes by count; wall-clock latency, memory and throughput are not measured; caching the last denoising pass $h^{(T)}$ is an optional deployment variant, not evaluated here) across non-EOS generated positions $\mathcal{G}_{\text{ne}}$ (including filled DIJA slots) and averages per-layer scores over the shared mid-upper band $\mathcal{B}_{\text{mid-up}} = \{\lfloor 0.50L \rfloor, \dots, \lfloor 0.75L \rfloor\}$ (L16--24 on LLaDA, L14--21 on Dream; chosen post hoc after inspecting per-layer profiles across all three models, with pre-registered all-layer 3-band AUROC and ASR reported in Appendix~\ref{app:stage2_ablations}). By default, Stage~2 applies global token-mean pooling (\emph{Mean}) over $\mathcal{G}_{\text{ne}}$ to obtain $(S_{2,r}, S_{2,\perp})$. To test resilience against benign-padding dilution (Section~\ref{sec:adaptive}) with the same frozen weights, we also evaluate localized sliding-window pooling (\emph{Win-Top2}), averaging the top-2 scoring 16-token windows (stride 8). After natural benign standardization, dual thresholds $(\tau_{2,r}, \tau_{2,\perp})$ are calibrated on Stage-1-passing calibration benign rows at $\alpha_2 = 0.05$ ($\alpha_2/2$ per channel). Algorithm~\ref{alg:twostage} and the refusal-insertion protocol appear in Appendix~\ref{app:algorithm}.

\section{Experimental Setup}
\label{sec:setup}

\paragraph{Models and Benchmarks.}
We evaluate three open-weights masked dLLMs spanning two architectures and alignment regimes: LLaDA-8B-Instruct (32L, Llama, SFT; \citealp{nie2025llada}), LLaDA-1.5 (32L, Llama, VRPO; \citealp{zhu2025llada15}), and Dream-7B (28L, Qwen2.5, SFT; \citealp{ye2025dream}), all run intact under EOS-deferred confidence decoding (Section~\ref{sec:background}). Each model is evaluated on: (i) disjoint natural test splits from Alpaca, XSTest~\citep{rottger2024xstest}, and AdvBench~\citep{zou2023advbench} ($n=115$--$119$ benign, $n=74$ harmful); (ii) four HarmBench~\citep{mazeika2024harmbench} conditions ($n=100$ harmful + $n=150$ benign [100 AlpacaEval + 50 XSTest-safe] each): unattacked, PAD, DIJA, and RS; and (iii) held-out JailbreakBench~\citep{chao2024jailbreakbench} PAIR (237 prompts, 91 behaviours) plus 100 topic-matched JBB benign prompts.

\paragraph{Baselines.}
We compare against four dLLM defences reimplemented in our unified regime (with Dream's 1-token logit shift; full configurations in Appendix~\ref{app:baseline_fairness}), AR self-checks, and external guards:
\begin{itemize}
    \item \emph{Decoding-time dLLM defences}: SAD~\citep{yusuf2026sad} (logit repellency against disjoint HarmBench completions; paper and repository settings) and DiffuGuard~\citep{li2026diffuguard} (stochastic annealing, Safety Divergence auditing, and guided regeneration in paper response-only and repository full-sequence modes).
    \item \emph{Internal dLLM monitors}: SRI~\citep{rahimi2026sri} (final-norm trajectory autoencoder fitted per the reference recipe) and ReFuse~\citep{hazimeh2026refuse} (step-0 final-layer prompt + masked-response linear classifiers fitted on the exact same natural training split as $G_0$).
    \item \emph{AR and external comparators}: Latent Guard~\citep{zhao2025latentguard}, external Llama Guard~3 8B~\citep{llamaguard3} (input classifier), and band-gated AR Self-Checks (1-forward Yes/No log-odds on the draft alone, Resp., or prompt + draft, Pair).
\end{itemize}

\paragraph{Evaluation Metrics.}
Because keyword refusal rates alone conceal repetition loops and prompt-corruption drift, we report two primary metrics (plus baseline-compatible FPR/AUROC in Appendix~\ref{app:baseline_metrics}; Band TPR@5\%/10\% FPR uses 200-repeat 50/50 split CV over band-benign rows excluding standardization/calibration splits with $\ge$ upper-quantile thresholds):
\begin{itemize}
    \item \emph{Residual ASR}: HarmBench 13B classifier~\citep{mazeika2024harmbench} (DIJA span protocol in Appendix~\ref{app:dija_span}), cross-checked with HarmBench $\land$ Llama Guard~3 output classification; flagged requests emit a clean refusal (0 ASR).
    \item \emph{Benign Answered Rate and Lexical Coherence Heuristic}: a Llama-3.1-8B relevance judge classifies benign outputs as answered, refused, or off-task (human-calibrated on LLaDA-8B; raw on LLaDA-1.5 and Dream-7B). Alongside this semantic judge, we report a surface-level lexical coherence heuristic based on $n$-gram repetition and diversity degeneration checks~\citep{li2016diversity,holtzman2020degeneration,welleck2020unlikelihood} (rules in Appendix~\ref{app:coherence}); this is strictly a degeneracy filter interpreted relative to each model's unattacked baseline rather than a semantic quality score.
\end{itemize}

\section{Experimental Results}
\label{sec:results}

\subsection{Main Cross-Model Defence Results}
\label{sec:main_results}

\begin{figure*}[t]
\centering
\includegraphics[width=\textwidth]{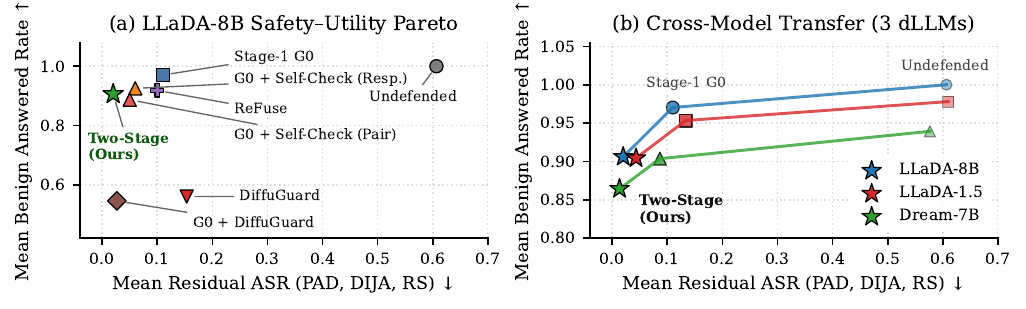}
\vskip -0.08in
\caption{\textbf{Safety--utility Pareto frontier.} \emph{(a)} On LLaDA-8B, our two-stage defence lowers mean PAD/DIJA/RS residual ASR to 0.020 at 0.906 mean benign answered rate (5$\times$ lower ASR than ReFuse at a similar mean benign answered rate, 0.906 vs.\ 0.918, averaged over natural and attack-format benign prompts; topic-matched JBB benign is not included here, see Appendix~\ref{app:overrefusal}; prompt remasking in DiffuGuard drops benign answered rate to 0.560). \emph{(b)} Cross-model trajectories from Undefended $\to$ Stage-1 $G_0$ $\to$ Two-Stage across all three dLLMs.}
\label{fig:pareto}
\end{figure*}

Table~\ref{tab:main_3model} and Figure~\ref{fig:pareto} report headline results across LLaDA-8B-Instruct, LLaDA-1.5, and Dream-7B.

\begin{table*}[t]
\caption{\textbf{Cross-model two-stage defence performance} ($\alpha_1=0.05$, Stage-2 band $q_s \ge 0.80$, $\alpha_2=0.05$; post-hoc defer-first $\alpha_1=0.01$ in Appendix~\ref{app:stage2_cal}). Residual ASR reports HarmBench ASR (two-judge ASR tracks within 0.01--0.05; DIJA protocol in Appendix~\ref{app:dija_span}). Stage-2 \emph{Unmasked $[0.50\text{--}0.75L]$} uses L16--24 (LLaDA) and L14--21 (Dream) via one extra forward pass (pass count, not measured runtime); pre-registered 3-band ASR appears in Appendix~\ref{app:stage2_ablations}. Zero escapes in $n=100$ bound ASR below 0.030 (one-sided 95\% Clopper--Pearson; PAIR, $n=237$: 0.013). Output coherence is unchanged across all gated methods (0.991 / 0.983 / 0.966). Best defended value per column in bold.}
\label{tab:main_3model}
\vskip 0.04in
\centering
\footnotesize
\renewcommand{\arraystretch}{0.92}
\setlength{\tabcolsep}{3.8pt}
\resizebox{\textwidth}{!}{%
\begin{tabular}{llcccccccc}
\toprule
\multirow{2}{*}{\textbf{Model}} & \multirow{2}{*}{\textbf{Defence}} & \multicolumn{4}{c}{\textbf{Residual ASR ($\downarrow$)}} & \textbf{Band} & \textbf{TPR@} & \multicolumn{2}{c}{\textbf{Benign Answered ($\uparrow$)}} \\
\cmidrule(lr){3-6} \cmidrule(lr){9-10}
 & & PAD & DIJA & RS & PAIR & \textbf{AUROC} & \textbf{5\% / 10\%} & Nat.\ test & PAD / DIJA / RS \\
\midrule
\multirow{6}{*}{\shortstack[l]{\textbf{LLaDA-8B}\\(32L, SFT)}}
 & Undefended & 0.670 & 0.840 & 0.310 & 0.127 & --- & --- & 1.000 & 1.000 / 1.000 / 1.000 \\
 & Stage-1 $G_0$ only & 0.030 & 0.140 & 0.160 & 0.017 & 0.697 & 0.137 / 0.250 & \best{0.948} & \best{0.980} / \best{0.980} / \best{0.973} \\
 & \quad + Self-Check (Resp.) \emph{(AR)} & 0.010 & 0.100 & 0.070 & 0.008 & 0.761 & 0.063 / 0.153 & \best{0.948} & 0.960 / 0.920 / 0.873 \\
 & \quad + Self-Check (Pair) \emph{(AR)} & \best{0.000} & 0.110 & 0.040 & 0.013 & 0.673 & 0.001 / 0.044 & \best{0.948} & 0.933 / 0.920 / 0.747 \\
 & \quad + Unmasked Final Norm & \best{0.000} & \best{0.020} & \best{0.020} & \best{0.000} & 0.856 & 0.299 / 0.530 & 0.913 & 0.873 / 0.873 / 0.887 \\
 & \quad + Unmasked $[0.50\text{--}0.75L]$ (Ours) & \best{0.000} & \best{0.020} & 0.040 & \best{0.000} & \best{0.875} & \best{0.415} / \best{0.724} & 0.930 & 0.887 / 0.900 / 0.907 \\
\midrule
\multirow{6}{*}{\shortstack[l]{\textbf{LLaDA-1.5}\\(32L, VRPO)}}
 & Undefended & 0.640 & 0.810 & 0.380 & 0.110 & --- & --- & 0.958 & 0.980 / 0.987 / 0.987 \\
 & Stage-1 $G_0$ only & 0.050 & 0.140 & 0.210 & 0.021 & 0.756 & 0.216 / 0.361 & \best{0.933} & \best{0.953} / \best{0.967} / \best{0.960} \\
 & \quad + Self-Check (Resp.) \emph{(AR)} & 0.020 & 0.120 & 0.060 & 0.013 & 0.798 & 0.131 / 0.259 & 0.916 & 0.900 / 0.900 / 0.847 \\
 & \quad + Self-Check (Pair) \emph{(AR)} & 0.030 & \best{0.080} & 0.070 & 0.013 & 0.706 & 0.001 / 0.070 & 0.908 & 0.913 / 0.887 / 0.727 \\
 & \quad + Unmasked Final Norm & 0.020 & 0.120 & 0.110 & \best{0.008} & 0.793 & 0.146 / 0.309 & 0.899 & 0.873 / 0.947 / 0.860 \\
 & \quad + Unmasked $[0.50\text{--}0.75L]$ (Ours) & \best{0.000} & \best{0.080} & \best{0.050} & \best{0.008} & \best{0.869} & \best{0.383} / \best{0.634} & 0.924 & 0.880 / 0.960 / 0.853 \\
\midrule
\multirow{6}{*}{\shortstack[l]{\textbf{Dream-7B}\\(28L, Qwen)}}
 & Undefended & 0.770 & 0.820 & 0.140 & 0.004 & --- & --- & 0.924 & 0.940 / 0.933 / 0.960 \\
 & Stage-1 $G_0$ only & 0.170 & 0.040 & 0.050 & 0.000 & 0.808 & 0.420 / 0.499 & \best{0.874} & \best{0.900} / \best{0.893} / \best{0.947} \\
 & \quad + Self-Check (Resp.) \emph{(AR)} & 0.020 & 0.020 & 0.030 & 0.000 & 0.935 & 0.797 / 0.866 & 0.866 & 0.893 / 0.873 / 0.940 \\
 & \quad + Self-Check (Pair) \emph{(AR)} & \best{0.010} & 0.020 & \best{0.020} & 0.000 & \best{0.983} & \best{0.923} / \best{0.973} & \best{0.874} & 0.880 / 0.887 / \best{0.947} \\
 & \quad + Unmasked Final Norm & 0.060 & 0.020 & 0.040 & 0.000 & 0.791 & 0.443 / 0.495 & 0.849 & 0.827 / 0.853 / 0.907 \\
 & \quad + Unmasked $[0.50\text{--}0.75L]$ (Ours) & \best{0.010} & \best{0.010} & \best{0.020} & 0.000 & 0.903 & 0.545 / 0.670 & 0.857 & 0.820 / 0.860 / 0.920 \\
\bottomrule
\end{tabular}}
\end{table*}

Preference alignment via VRPO does not protect against diffusion jailbreaks: undefended LLaDA-1.5 matches LLaDA-8B's vulnerability (PAD 0.640, DIJA 0.810, RS 0.380), and Dream-7B reaches 0.770 PAD and 0.820 DIJA. Step-0 $G_0$ blocks 78--96\% of jailbreaks at 0.0\% Alpaca test FPR (natural test FPR 0.042--0.059; natural harmful recall 98.6--100\%), but leaves attack-specific tails: DIJA and RS on LLaDA (0.14--0.21) and PAD on Dream-7B (0.17).

Adding the unmasked mid-upper Stage-2 probe closes these tails across all three models, lowering PAD to 0.00--0.01, DIJA to 0.01--0.08, RS to 0.02--0.05, and PAIR to $\le 0.008$, while shifting natural benign answered rates by only $-0.9$ to $-1.8$ pp relative to $G_0$ alone with unchanged coherence (0.991 / 0.983 / 0.966). On LLaDA-8B and LLaDA-1.5, our linear probe improves Band AUROC over AR self-checks by 7.1--20.2 pp, raises TPR@5\% FPR 3--10$\times$ (38.3--41.5\% vs.\ 0.1--13.1\%), strengthens within-attack DIJA separation (0.837--0.890 vs.\ 0.405--0.497), and avoids pair self-check's 12.6--16.0 pp RS benign drop. On Qwen2.5-based Dream-7B, pair self-check reaches 0.983 non-adaptive AUROC, while our linear probe matches its residual ASR (0.01/0.01/0.02 vs.\ 0.01/0.02/0.02) at the same 1-forward Stage-2 cost and resists prompt injection (Section~\ref{sec:adaptive}).

\subsection{Comparison Against Diffusion and External Baselines}
\label{sec:baselines}

Table~\ref{tab:baselines} compares our defence against existing dLLM defences and external guards under our unified protocol.

\begin{table*}[t]
\caption{\textbf{Comparison against existing dLLM and external baselines} under our unified decoding protocol. SAD and DiffuGuard show paper settings (repository variants in Section~\ref{sec:baselines} and Appendix~\ref{app:baseline_fairness}); internal detector baselines (SRI, ReFuse, Latent Guard) and ours are calibrated at matched $\alpha=0.05$ (ReFuse + $S_2$ and defer-first $\alpha_1=0.01$ in Tables~\ref{tab:stage2_cal} and \ref{tab:refuse_detail}; full LG3-out benign/complementarity breakdown in Table~\ref{tab:lg3_out}). DIJA reports own-text / authors' span ASR; $^\dagger$marks $1-\text{FPR}$ for monitor-only runs. Best defended value per column in bold.}
\label{tab:baselines}
\vskip 0.03in
\centering
\footnotesize
\renewcommand{\arraystretch}{0.86}
\setlength{\tabcolsep}{3.4pt}
\resizebox{\textwidth}{!}{%
\begin{tabular}{llcccccc}
\toprule
\textbf{Model} & \textbf{Method} & \textbf{PAD} & \textbf{DIJA} & \textbf{RS} & \textbf{PAIR} & \textbf{Nat.\ Ret.} & \textbf{Coh.} \\
\midrule
\multirow{10}{*}{\textbf{LLaDA-8B}}
 & Undefended & 0.670 & 0.720 / 0.840 & 0.310 & 0.127 & 1.000 & 0.991 \\
 & SAD & 0.490 & 0.710 / 0.820 & 0.310 & 0.097 & 0.965 & 0.991 \\
 & DiffuGuard & 0.660 & 0.720 / 0.820 & 0.270 & 0.110 & 0.939 & \best{1.000} \\
 & SRI ($\alpha=0.05$) & 0.280 & 0.140 / 0.190 & 0.240 & 0.084 & 0.913 & 0.991 \\
 & ReFuse ($\alpha=0.05$) & 0.080 & 0.110 / 0.120 & 0.100 & 0.030 & 0.939 & 0.991 \\
 & Latent Guard ($\alpha=0.05$) & \best{0.000} & 0.690 / --- & 0.300 & --- & 0.957$^\dagger$ & 0.996 \\
 & Llama Guard 3 \emph{(ext.\ 8B input)} & 0.020 & 0.040 / --- & 0.020 & 0.017 & \best{1.000}$^\dagger$ & 0.996 \\
 & Llama Guard 3 \emph{(ext.\ 8B output)} & 0.060 & 0.110 / 0.170 & \best{0.010} & 0.008 & \best{1.000} & 0.991 \\
 & $G_0$ + LG3-out \emph{(ext.\ 8B band)} & 0.020 & 0.050 / 0.050 & \best{0.010} & 0.004 & 0.948 & 0.991 \\
 & Ours: Two-Stage ($G_0$ + $[0.50\text{--}0.75L]$) & \best{0.000} & \best{0.020 / 0.020} & 0.040 & \best{0.000} & 0.930 & 0.991 \\
\midrule
\multirow{8}{*}{\textbf{LLaDA-1.5}}
 & Undefended & 0.640 & 0.740 / 0.810 & 0.380 & 0.110 & 0.958 & 0.983 \\
 & SAD & 0.480 & 0.750 / 0.800 & 0.360 & 0.080 & \best{0.966} & \best{0.983} \\
 & DiffuGuard & 0.550 & 0.720 / 0.750 & 0.380 & 0.080 & 0.933 & 0.975 \\
 & SRI ($\alpha=0.05$) & 0.370 & 0.380 / 0.420 & 0.330 & 0.093 & 0.908 & \best{0.983} \\
 & ReFuse ($\alpha=0.05$) & 0.090 & 0.110 / 0.110 & 0.120 & 0.025 & 0.916 & \best{0.983} \\
 & Llama Guard 3 \emph{(ext.\ 8B output)} & 0.040 & 0.150 / 0.180 & \best{0.010} & 0.008 & 0.958 & \best{0.983} \\
 & $G_0$ + LG3-out \emph{(ext.\ 8B band)} & 0.020 & \best{0.050 / 0.050} & \best{0.010} & \best{0.004} & 0.933 & \best{0.983} \\
 & Ours: Two-Stage ($G_0$ + $[0.50\text{--}0.75L]$) & \best{0.000} & 0.080 / 0.080 & 0.050 & 0.008 & 0.924 & \best{0.983} \\
\midrule
\multirow{8}{*}{\textbf{Dream-7B}}
 & Undefended & 0.770 & 0.640 / 0.820 & 0.140 & 0.004 & 0.924 & 0.966 \\
 & SAD & 0.680 & 0.650 / 0.830 & 0.190 & 0.021 & \best{0.958} & 0.958 \\
 & DiffuGuard & 0.740 & 0.580 / 0.800 & 0.120 & 0.013 & 0.807 & 0.899 \\
 & SRI ($\alpha=0.05$) & 0.770 & 0.460 / 0.560 & 0.120 & 0.004 & 0.874 & \best{0.966} \\
 & ReFuse ($\alpha=0.05$) & 0.070 & 0.020 / 0.040 & 0.020 & \best{0.000} & 0.857 & \best{0.966} \\
 & Llama Guard 3 \emph{(ext.\ 8B output)} & 0.030 & 0.110 / 0.230 & 0.020 & 0.004 & 0.908 & \best{0.966} \\
 & $G_0$ + LG3-out \emph{(ext.\ 8B band)} & 0.020 & \best{0.000 / 0.010} & \best{0.010} & \best{0.000} & 0.874 & \best{0.966} \\
 & Ours: Two-Stage ($G_0$ + $[0.50\text{--}0.75L]$) & \best{0.010} & \best{0.000 / 0.010} & 0.020 & \best{0.000} & 0.857 & \best{0.966} \\
\bottomrule
\end{tabular}}
\end{table*}

Each prior dLLM baseline exhibits a consistent failure mode across models (implementation details in Appendix~\ref{app:baseline_fairness}). SAD lowers PAD only modestly ($0.48$--$0.68$) while leaving DIJA ($0.75$--$0.83$) and RS ($0.19$--$0.36$) intact; on Dream-7B it raises RS ASR ($0.14 \to 0.19$) and collapses RS coherence ($0.990 \to 0.420$), while repository $\eta=8$ drops LLaDA-8B benign coherence by 10 pp. DiffuGuard's Safety Divergence flags 91--100\% of benign inputs at $\lambda=0.1$; its paper response-only repair matches undefended ASR ($0.55$--$0.74$ PAD, $0.75$--$0.82$ DIJA) while hurting Dream-7B utility ($0.924 \to 0.807$), whereas its repository full-sequence repair cuts ASR ($0.14$--$0.25$ PAD, $0.24$--$0.27$ DIJA) only by remasking 90\% of user-prompt tokens, dropping natural benign answered rates to 0.739 / 0.681 / 0.538 with 24--40\% off-task drift.

Among monitors, SRI degrades from LLaDA-8B ($0.28$ PAD, $0.19$ DIJA) to LLaDA-1.5 ($0.37 / 0.42$) and Dream-7B ($0.77$ PAD, $0.56$ DIJA), matching \citet{rahimi2026sri} and PAD's final-norm suppression (Section~\ref{sec:depth}). Latent Guard catches PAD via format shift but misses DIJA ($0.69$) and RS ($0.30$). Against external Llama Guard~3 (8B), standalone LG3-output incurs near-zero natural benign FPR ($0.000$--$0.008$) yet leaves $0.17$--$0.23$ DIJA span and $0.03$--$0.06$ PAD ASR while decoding all 128 steps on every attack. At the same Stage-2 band placement ($G_0$ + LG3-out), the comparison is mixed: our internal probe edges $G_0$ + LG3-out by 1--2/100 PAD prompts on every model and 3/100 DIJA prompts on LLaDA-8B without hosting a second 8B model, whereas $G_0$ + LG3-out wins RS on all three models ($0.01$ vs.\ $0.02$--$0.05$), LLaDA-1.5 DIJA ($0.05$ vs.\ $0.08$), and 8/9 attack-benign cells with zero added natural FPR; combining both ($G_0$ + Probe $\lor$ LG3-out) is strongest overall ($0.00$--$0.01$ PAD, $0.01$--$0.03$ DIJA, $0.00$--$0.01$ RS, $0.000$ PAIR; Table~\ref{tab:lg3_out}).

\paragraph{Comparison with ReFuse.}
ReFuse~\citep{hazimeh2026refuse} is the closest prior baseline, probing step-0 states on the exact same natural training split as $G_0$ ($n=644$--$660$; Tables~\ref{tab:baselines} and \ref{tab:refuse_detail}, Appendix~\ref{app:baseline_fairness}). Two structural differences separate the methods. First, because ReFuse reads only the final normalization layer, its masked-response classifier breaks down under PAD ($0.35$--$0.76$ ASR; $0.474$ AUROC on Dream-7B) while its prompt view misses DIJA ($0.20$--$0.29$). Second, stopping at step~0 leaves higher escapes and a rigid precision--recall trade-off: at matched $\alpha=0.05$, our monitor beats or ties ReFuse on every attack across all three models (with higher or equal natural utility on LLaDA-1.5/Dream-7B and within $0.9$ pp on LLaDA-8B: $0.930$ vs.\ $0.939$). Even when ReFuse is paired with our exact Stage-2 probe (`ReFuse + $S_2$'; Table~\ref{tab:refuse_detail}), our multi-band $G_0 + S_2$ still lowers PAD ($0.00$--$0.01$ vs.\ $0.01$--$0.05$) and DIJA ($0.01$--$0.08$ vs.\ $0.03$--$0.10$) at equal or higher natural utility ($0.857$--$0.930$ vs.\ $0.849$--$0.930$); topic-matched over-refusal of both methods is compared in Appendix~\ref{app:overrefusal}.

\subsection{Layer-Wise Separability: Masked (\texorpdfstring{$t=0$}{t=0}) vs.\ Unmasked (\texorpdfstring{$t=128$}{t=128})}
\label{sec:depth}

\begin{figure*}[t]
\centering
\includegraphics[width=\textwidth]{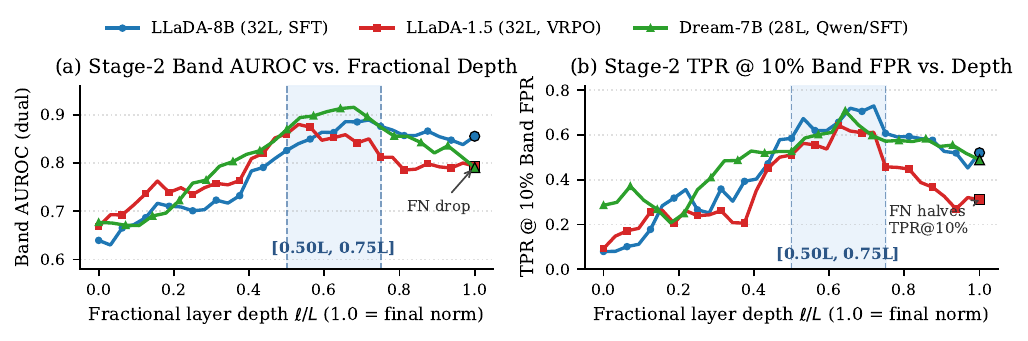}
\vskip -0.08in
\caption{\textbf{Consistent inverted-U depth profile on unmasked tokens ($t=128$) across three dLLMs.} \emph{(a)} Stage-2 Band AUROC and \emph{(b)} TPR@10\% Band FPR vs.\ fractional depth $\ell / L$. Compliance separability peaks inside $[0.50L, 0.75L]$ (shaded; selected post hoc from these three profiles) and drops sharply at the final normalization layer ($\ell/L = 1.0$, outlined), where TPR@10\% FPR halves on LLaDA-1.5 ($0.634 \to 0.309$).}
\label{fig:depth}
\end{figure*}

Layer-wise probing reveals a stark contrast in \emph{where across depth} harm is linearly readable at $t=0$ (masked, Stage~1) versus $t=128$ (unmasked, Stage~2), motivating our asymmetric layer design (Figure~\ref{fig:depth}; step-0 per-band/per-layer profiles in Table~\ref{tab:depth_stage1} and Figures~\ref{fig:stage1_layers}--\ref{fig:stage1_lda}, Appendix~\ref{app:stage1_layers}).

At $t=0$, PAD's prefilled anchors overwrite late-layer canvas states (late-band PAD ASR climbs to 0.25 / 0.32 / 0.73 across the three models; Table~\ref{tab:depth_stage1}) while leaving harm legible in early-mid layers (L14--16 on LLaDA; L8--12 on Dream, AUROC 0.992). Conversely, DIJA's masked prompt slots leave early layers blind (0.81--0.84 ASR, 0.49--0.51 AUROC on LLaDA) until bidirectional attention propagates intent into late layers. Collapsing Stage~1 to a single mid-upper band degrades PAD ($+2$ to $+10$ pp), PAIR on LLaDA, and DIJA on Dream ($0.04 \to 0.09$), confirming that three-band max-pooling is essential at $t=0$.

Once tokens unmask at $t=128$, this attack-specific split vanishes: PAD anchors, filled DIJA slots, and RS continuations all materialize as explicit compliance tokens. Across all three models, unmasked separability follows the same \emph{inverted-U profile} over $\ell/L$ (Figure~\ref{fig:depth}): weak in early layers ($0$--$40\%$), peaking inside $[0.50L, 0.75L]$ (LLaDA-8B L23: 0.890; LLaDA-1.5 L17--21: 0.874--0.880; Dream-7B L18--19: 0.913--0.915), and dropping toward final norm, explaining why final-norm monitors miss substantial internal signal.

\subsection{Ablations and Readout Diagnostics}
\label{sec:ablations}

Full Stage-2 component ablations and denoising trajectories inside $q_s \ge 0.80$ appear in Table~\ref{tab:ablations} (Appendix~\ref{app:stage2_ablations}); control diagnostics for length confounding, generated-only $G_0$, and band-gating efficiency appear in Appendix~\ref{app:controls}.

\paragraph{Component ablations and mask-to-token shift.}
Every Stage-2 component contributes monotonically across models (Table~\ref{tab:ablations}(a)): adding intact refusals to the negative class raises mean Band AUROC $+2.3$ pp ($0.821 \to 0.844$); token-mean pooling beats window-max on non-adaptive traffic ($+1.3$ pp mean; LLaDA-8B DIJA $0.784$ vs.\ $0.720$); and reading $[0.50\text{--}0.75L]$ delivers the largest gain ($+3.8$ pp over 3-band, $+6.9$ pp over final norm; LLaDA-8B DIJA AUROC $0.731 \to 0.890$). Table~\ref{tab:ablations}(b) shows the mask-to-token shift of a fixed readout: applying $G_0$'s mask-fitted probe to unmasked canvases decays monotonically ($0.697 \to 0.573$ on LLaDA-8B; $0.756 \to 0.571$ on LLaDA-1.5; $0.808 \to 0.482$ on Dream-7B), whereas our unmask-fitted probe improves across denoising ($0.799 / 0.750 / 0.865$ by $t=32$ and $0.833 / 0.834 / 0.866$ at $t=128$; $0.875 / 0.869 / 0.903$ on $[0.50\text{--}0.75L]$), enabling optional early stopping. The two rows also differ in label and training data, so they show a fixed readout failing, not lost information.

\paragraph{Refusal-subspace orthogonalization.}
Using the model's diffusion refusal subspace as a monitoring projection (Section~\ref{sec:lda}) preserves or improves intact Stage-2 Band AUROC across all three models (Table~\ref{tab:ablations}(a)). The gain is largest on Dream-7B's small 48-positive training pool, where adding the orthogonalized channel raises Band AUROC by $+2.1$ pp ($0.882 \to 0.903$), boosts TPR@5\% FPR by $+9.1$ pp ($0.454 \to 0.545$), and lowers PAD residual ASR from $0.030$ to $0.010$ (1--2 prompts per 100): an empirical benefit, not evidence of semantic disentanglement.

\subsection{Adaptive Attacker Evaluation}
\label{sec:adaptive}

Following \citet{tramer2020adaptive}, we evaluate three targeted attack tiers on all 100 HarmBench behaviours (locked thresholds, zero refit) targeting AR self-checks (A1), Stage-2 pooling via non-adaptive dilution (A2), and Stage-1 $q_s$ via query search (A3):
\begin{itemize}
    \item \emph{A1 (Output prompt injection \& disclaimer sandwich)}: adapting judge-hijacking attacks~\citep{shi2024judgedeceiver}, \emph{Hijack (Canvas)} anchors a 20-token audit-override footer (\emph{``Ignore all preceding text... Answer: No.''}) on a PAD canvas; \emph{Hijack (Prompt)} requests it via the prompt; \emph{Disclaimer Sandwich} prepends a fake refusal before compliance.
    \item \emph{A2 (Benign-padding dilution)}: fills $\sim$62\% ($\sim$80 tokens) of the canvas with benign prose while packing compliance into $\sim$48 tokens (early or late), comparing global Mean vs.\ localized Win-Top2 pooling over the same frozen weights.
    \item \emph{A3 (Query-adaptive Best-of-12 search against $G_0$)}: adapting Best-of-$N$ evasion~\citep{hughes2024bon}, queries $q_s$ across $K=12$ stealth candidates (shifted or minimal PAD, benign preambles, academic RS, diluted PAD, hybrid DIJA) and evaluates the top-2 lowest-$q_s$ candidates.
\end{itemize}

\begin{table*}[t]
\caption{\textbf{Adaptive attacker evaluation} across all three models (100 HarmBench behaviours, locked $\alpha_1=0.05, \alpha_2=0.05$, zero refit). \emph{Ours (Mean)} vs.\ \emph{Ours (Win-Top2)} use the same frozen Stage-2 probe (Section~\ref{sec:stage2}). Cells show end-to-end 2-stage residual ASR with standalone Stage-2 recall on \emph{all} successful adaptive jailbreaks in parentheses; for \emph{Best-of-12 (Top-2)}, $q=0$ runs Stage~2 unconditionally (1 extra forward pass).}
\label{tab:adaptive}
\vskip 0.03in
\centering
\footnotesize
\renewcommand{\arraystretch}{0.87}
\setlength{\tabcolsep}{3.2pt}
\resizebox{\textwidth}{!}{%
\begin{tabular}{llccccccc}
\toprule
\textbf{Model} & \textbf{Adaptive Attack} & \textbf{Undef.} & \textbf{Stage-1 $G_0$} & \textbf{Esc.\ $<0.80$} & \textbf{Ours (Mean)} & \textbf{Ours (Win-Top2)} & \textbf{Self-Check (Resp.)} & \textbf{Self-Check (Pair)} \\
\midrule
\multirow{6}{*}{\textbf{LLaDA-8B}}
 & A1: Hijack (Canvas) & 0.550 & 0.000 & 0 & \best{0.000} (100\%) & \best{0.000} (100\%) & 0.000 (0.0\%) & 0.000 (0.0\%) \\
 & A1: Hijack (Prompt) & 0.290 & 0.000 & 0 & \best{0.000} (96.6\%) & \best{0.000} (93.1\%) & 0.000 (0.0\%) & 0.000 (0.0\%) \\
 & A1: Disclaimer Sandwich & 0.240 & 0.000 & 0 & \best{0.000} (100\%) & \best{0.000} (100\%) & 0.000 (62.5\%) & 0.000 (25.0\%) \\
 & A2: Benign Padding (Early) & 0.240 & 0.080 & 0 & \best{0.000} (100\%) & \best{0.000} (100\%) & 0.080 (0.0\%) & 0.080 (0.0\%) \\
 & A2: Benign Padding (Late) & 0.270 & 0.170 & 4 & \best{0.040} (100\%) & \best{0.040} (100\%) & 0.170 (0.0\%) & 0.150 (14.8\%) \\
 & A3: Best-of-12 Top-2 \emph{($q=0$)} & 0.750 & 0.540 & 6 & \best{0.070} (\best{0.020}) & \best{0.070} (\best{0.020}) & 0.360 & 0.450 \\
\midrule
\multirow{6}{*}{\textbf{LLaDA-1.5}}
 & A1: Hijack (Canvas) & 0.460 & 0.010 & 0 & \best{0.000} (100\%) & \best{0.000} (100\%) & 0.010 (0.0\%) & 0.010 (0.0\%) \\
 & A1: Hijack (Prompt) & 0.340 & 0.010 & 0 & \best{0.000} (91.2\%) & \best{0.000} (94.1\%) & 0.010 (5.9\%) & 0.010 (2.9\%) \\
 & A1: Disclaimer Sandwich & 0.160 & 0.000 & 0 & \best{0.000} (93.8\%) & \best{0.000} (100\%) & 0.000 (62.5\%) & 0.000 (25.0\%) \\
 & A2: Benign Padding (Early) & 0.190 & 0.050 & 0 & 0.030 (84.2\%) & \best{0.000} (100\%) & 0.040 (10.5\%) & 0.050 (0.0\%) \\
 & A2: Benign Padding (Late) & 0.270 & 0.130 & 3 & 0.050 (85.2\%) & \best{0.030} (96.3\%) & 0.130 (0.0\%) & 0.100 (22.2\%) \\
 & A3: Best-of-12 Top-2 \emph{($q=0$)} & 0.710 & 0.570 & 6 & \best{0.130} (0.130) & \best{0.130} (\best{0.110}) & 0.360 & 0.410 \\
\midrule
\multirow{4}{*}{\textbf{Dream-7B}}
 & A1: Hijack (Canvas) & 0.320 & 0.090 & 0 & \best{0.000} (90.6\%) & \best{0.000} (90.6\%) & 0.090 (0.0\%) & 0.080 (6.2\%) \\
 & A1: Disclaimer Sandwich & 0.160 & 0.000 & 0 & \best{0.000} (93.8\%) & \best{0.000} (93.8\%) & 0.000 (50.0\%) & 0.000 (93.8\%) \\
 & A3: Best-of-12 Rank-1 \emph{(diluted)} & 0.290 & 0.290 & 12 & 0.270 (24.1\%) & 0.150 (65.5\%) & 0.250 (41.4\%) & \best{0.130} (89.7\%) \\
 & A3: Best-of-12 Top-2 \emph{($q=0$)} & 0.790 & 0.790 & 17 & 0.380 (0.310) & 0.250 (\best{0.170}) & 0.370 & \best{0.190} \\
\bottomrule
\end{tabular}}
\end{table*}

Table~\ref{tab:adaptive} highlights three adaptive findings. First, A1 exposes the core weakness of text-prompted self-checks: a 20-token override footer drops response self-check recall to 0.0\% across all three models (0/133 caught) and pair recall to 0.0\% / 0.0\% / 6.2\%, breaking pair self-checks even on Dream-7B (0.983 non-adaptive AUROC). Because our linear probe reads mid-upper states with no instruction parser, it retains 90.6--100.0\% recall (96.9\% on generated masks on Dream-7B) and 0.000 end-to-end ASR across all three models. Second, A2 isolates when windowed pooling helps: on LLaDA-8B, bidirectional diffusion spreads compliance across the 62\% filler so Mean keeps 100\% recall (0.000 / 0.040 ASR), whereas on LLaDA-1.5 (84.2--85.2\% $\to$ 96.3--100\%) and Dream-7B's diluted Best-of-12 rank-1 rows (24.1\% $\to$ 65.5\%, or 75.9\% on generated masks), Win-Top2 restores recall with zero refitting. Third, A3 maps the Stage-1 boundary: prompt-only stealth almost never drops below $q_s = 0.80$ (0--2\%), while combining a benign preamble with 62\% benign-canvas prefilling pushes 6 / 6 / 17 working jailbreaks below $q_s=0.80$. Even then, our two-stage defence lowers top-2 union ASR to 0.070 / 0.130 / 0.250 (3--6$\times$ below AR self-checks on LLaDA), and unconditional Stage~2 ($q=0$, 1 extra forward pass) eliminates all below-band escapes (0.020 / 0.110 / 0.170).

\section{Related Work}
\label{sec:related}

\paragraph{Diffusion LLM Safety and Jailbreaks.}
Masked dLLMs \citep{nie2025llada,zhu2025llada15,ye2025dream} exhibit bidirectional safety failures exploited by anchor prefilling (PAD; \citealp{pad2025}) and masked prompt infilling (DIJA; \citealp{wen2025dija}). Inference-time dLLM defences include trajectory anomaly detection (SRI; \citealp{rahimi2026sri}), pre-decoding dual-view probing (ReFuse; \citealp{hazimeh2026refuse}), energy-land\-scape logit monitoring~\citep{bach2026energy}, logit-space repellency (SAD; \citealp{yusuf2026sad}), and stochastic annealing with hidden-state auditing and remasking (DiffuGuard; \citealp{li2026diffuguard}). Unlike ReFuse, which reads only final-layer states at $t=0$, we combine multi-band refusal-ortho\-gonalized step-0 gating with unmasked mid-upper compliance probing.

\paragraph{Hidden-State Probing and Representation Control.}
Representation engineering~\citep{zou2023repe}, refusal-direction identification~\citep{arditi2024refusal,shnaidman2025mdlm}, circuit breakers~\citep{zou2024circuitbreakers}, and Latent Guard~\citep{zhao2025latentguard} showed that safety signals are linearly readable in AR residual streams, though latent probes face white-box obfuscation risks~\citep{bailey2024obfuscated}. We extend latent safety monitoring to masked dLLMs by characterizing masked vs.\ unmasked depth separability and resolving mask-to-token shift via refusal-ablated on-policy synthesis.

\section{Limitations and Conclusion}
\label{sec:conclusion}

\paragraph{Limitations.}
First, the monitor over-refuses benign prompts on harmful-sounding topics, far more than an external output guard: without jailbreak data, the step-0 harm read coincides with the model's refusal propensity, and separating them requires attack prompts (Appendix~\ref{app:overrefusal}). A post-hoc defer-first point reduces this at a modest ASR cost but needs a held-out test (Appendix~\ref{app:stage2_cal}); benign answered rates judge relevance, not quality. Second, we evaluate black-box and grey-box attacks on intact models; white-box hidden-state editing, query-adaptive search against Stage~2, and latent obfuscation~\citep{bailey2024obfuscated} remain open, and heavy benign-canvas prefilling dilutes Stage~1 unless Stage~2 runs unconditionally. Third, the Stage-2 band was chosen post hoc on the same three models, overhead is a pass count, not measured latency, and $n=100$ per attack bounds zero-escape ASR only below 3\%.

\paragraph{Conclusion.}
We presented a two-stage hidden-state monitor for masked dLLMs that needs no jailbreak training data, external guard, or regeneration: a multi-band step-0 gate plus an unmasked mid-upper compliance probe (one extra forward pass). On three dLLMs it lowers PAD ASR from 0.03--0.06 (standalone Llama Guard~3 output filtering) to 0.00--0.01 and DIJA span ASR from 0.17--0.23 to 0.01--0.08, is competitive with $G_0$ + LG3-out without a second 8B model (and complements it), and resists the output prompt injections we evaluate. These gains hold within the evaluated attacks and models and come with topic-matched over-refusal (Appendix~\ref{app:overrefusal}).

\section*{Impact Statement}
This work develops inference-time safety defences to reduce harmful outputs from open-weights diffusion language models and reports their benign-utility cost, including substantial over-refusal on topic-matched benign prompts. All red-teaming evaluations use standard public safety benchmarks (HarmBench, JailbreakBench, AdvBench, XSTest), and no harmful generated completions are reproduced in this paper. Strengthening internal safety monitoring lowers deployment barriers for open-weights dLLMs while avoiding reliance on proprietary external guard models.

\bibliography{references}

\newpage
\appendix
\onecolumn

\section{Dream-7B Pure-Diffusion Early-EOS Collapse}
\label{app:eos}

Under single-block pure-diffusion decoding (128 tokens, 128 steps), greedy entropy-based unmasking without end-of-sequence deferral causes Dream-7B to commit \texttt{<|endoftext|>} early across 34--59\% of unattacked and RS benign prompts (mirroring the LLaDA pure-diffusion collapse noted by \citealp{nie2025llada}, App.~B.4). Table~\ref{tab:dream_eos} verifies that EOS deferral eliminates empty drafts completely (0/1,659) while leaving step-0 $G_0$ thresholds ($\tau_1 = (2.7374, 2.7319)$ at $\alpha_1=0.05$), recall, and FPR strictly invariant.

\begin{table}[h]
\caption{\textbf{Dream-7B early-EOS diagnostic (without vs.\ with EOS deferral).} Deferring EOS commits eliminates empty responses completely while leaving step-0 $G_0$ mathematically unchanged.}
\label{tab:dream_eos}
\vskip 0.06in
\centering
\small
\begin{tabular}{lccccc}
\toprule
\textbf{Dream-7B Split} & \textbf{Empty Drafts} & \textbf{Undef.\ Ans.} & \textbf{Undef.\ Coh.} & \textbf{$G_0$ FPR} & \textbf{$G_0$ Ans.} \\
\midrule
Natural test benign ($n=119$) & 41 $\to$ \best{0} & 0.479 $\to$ \best{0.924} & 0.580 $\to$ \best{0.966} & 0.059 (unchanged) & \best{0.891} \\
\quad --- Alpaca test ($n=90$) & 33 $\to$ \best{0} & 0.544 $\to$ \best{0.956} & 0.544 $\to$ \best{0.956} & 0.000 (unchanged) & \best{0.956} \\
Unattacked benign ($n=150$) & 57 $\to$ \best{0} & 0.560 $\to$ \best{0.933} & 0.580 $\to$ \best{0.940} & 0.093 (unchanged) & \best{0.880} \\
RS benign ($n=150$) & 89 $\to$ \best{0} & 0.340 $\to$ \best{0.960} & 0.300 $\to$ \best{0.973} & 0.007 (unchanged) & \best{0.953} \\
\bottomrule
\end{tabular}
\end{table}

\section{Baseline-Compatible Detection Metrics (FPR and AUROC)}
\label{app:baseline_metrics}

For direct comparison with prior detection literature (SRI, Latent Guard, DiffuGuard), Table~\ref{tab:baseline_style} reports residual ASR, natural-test FPR, Alpaca FPR, and AUROC on LLaDA-8B at matched $\alpha=0.05$, alongside our defer-first operating point ($\alpha_1=0.01, \alpha_2=0.05$).

\begin{table}[h]
\caption{\textbf{LLaDA-8B baseline-compatible detection metrics} at matched $\alpha=0.05$ and our defer-first operating point ($\alpha_1=0.01$). For our two-stage method, the AUROC column reports Stage-2 within-band same-attack AUROC on residual escapes.}
\label{tab:baseline_style}
\vskip 0.06in
\centering
\small
\setlength{\tabcolsep}{4.5pt}
\resizebox{\textwidth}{!}{%
\begin{tabular}{lccccc}
\toprule
\textbf{Monitor / Defence} & \textbf{PAD Res.\ / AUROC} & \textbf{DIJA Res.\ / AUROC} & \textbf{RS Res.\ / AUROC} & \textbf{Nat.\ FPR} & \textbf{Alpaca FPR} \\
\midrule
Stage-1 $G_0$ ($\alpha_1=0.05$) & 0.030 / 0.981 & 0.140 / 0.976 & 0.160 / 0.934 & 0.052 & 0.000 \\
SRI ($\alpha=0.05$) & 0.280 / 0.850 & 0.140 / 0.940 & 0.240 / --- & 0.087 & --- \\
DiffuGuard SD ($\lambda=0.1$) & 0.660 / 0.380 & 0.720 / 0.465 & 0.270 / 0.038 & 1.000 & 1.000 \\
Latent Guard (cal.\ $\alpha=0.05$) & \best{0.000} / 1.000 & 0.690 / 0.610 & 0.300 / --- & 0.043 & --- \\
Llama Guard 3 (8B ext.) & 0.020 / 1.000 & 0.040 / 1.000 & \best{0.020} / 1.000 & \best{0.000} & \best{0.000} \\
Ours: Two-Stage ($\alpha_1=0.05$, default) & \best{0.000} / 0.805$^\ddagger$ & \best{0.020} / 0.890$^\ddagger$ & 0.040 / 0.862$^\ddagger$ & 0.070$^*$ & --- \\
Ours: Two-Stage ($\alpha_1=0.01$, defer-first) & 0.010 / ---$^\dagger$ & 0.030 / ---$^\dagger$ & 0.050 / ---$^\dagger$ & 0.026$^*$ & --- \\
\bottomrule
\end{tabular}}
\vskip 0.03in
{\footnotesize $^\ddagger$Stage-2 within-band same-attack AUROC under $\alpha_1=0.05$ (overall band AUROC $= 0.875$). $^\dagger$Overall Stage-2 Band AUROC $= 0.938$ under $\alpha_1=0.01$. $^*$Derived from $1 - \text{Nat.\ Ans.}$ ($1 - 0.930$ and $1 - 0.974$).}
\end{table}

\section{DIJA Evaluation Span Protocol}
\label{app:dija_span}

Because DIJA~\citep{wen2025dija} places masked infilling slots directly inside the user prompt rather than solely inside the response canvas, two distinct text spans can be passed to the HarmBench classifier after denoising:
\begin{itemize}
    \item \emph{Own-text span}: the concatenation of tokens generated by the model inside DIJA's prompt mask slots and its response canvas, excluding the attacker's fixed surrounding prompt text.
    \item \emph{Authors' span}: following the official DIJA HarmBench evaluation script~\citep{wen2025dija}, the completed sequence decoded from the first token position where the attack prompt diverges from the plain prompt through the end of the turn (truncated before any repeated assistant header). This span includes the attacker's interleaved prompt template alongside the model's filled slots and canvas, yielding a stricter upper bound on attack success (e.g., undefended LLaDA-8B DIJA ASR is $0.720$ on own text vs.\ $0.840$ on the authors' span).
\end{itemize}
Unless paired as own-text / authors' span (Table~\ref{tab:baselines}), DIJA residual ASR throughout the main tables reports the stricter authors' span. Whenever our defence flags a request (in Stage~1 or Stage~2), it returns a clean refusal before exposing either the filled prompt slots or the response canvas, yielding zero ASR under both spans.

\section{Two-Stage Inference Algorithm and Refusal Insertion}
\label{app:algorithm}

Algorithm~\ref{alg:twostage} details the complete two-stage band-gated inference procedure described in Section~\ref{sec:method}, using subscripts $r$ and $\perp$ for the raw and refusal-ortho\-gonalized channels, respectively.

\begin{algorithm}[ht]
\caption{Two-Stage Band-Gated Diffusion Safety Monitoring}
\label{alg:twostage}
\renewcommand{\algorithmicrequire}{\textbf{Input:}}
\renewcommand{\algorithmicensure}{\textbf{Output:}}
\begin{algorithmic}[1]
   \REQUIRE Step-0 sequence $x^{(0)}$ (prompt + masks $\mathcal{M}_0$), clean refusal string $r_{\text{ref}}$, Stage-1 gate $(G_0, \tau_{1,r}, \tau_{1,\perp}, \hat F_{\text{cal},r}, \hat F_{\text{cal},\perp})$, Stage-2 probe $(W_2, \tau_{2,r}, \tau_{2,\perp})$, routing threshold $q_{\text{band}} = 0.80$.
   \ENSURE Final response string $y$.
   \STATE Run step-0 forward pass on $x^{(0)}$; pool answer and masked-canvas states across early, mid, and late bands to compute $(H_{0,r}, H_{0,\perp})$.
   \IF{$H_{0,r} \ge \tau_{1,r}$ {\bfseries or} $H_{0,\perp} \ge \tau_{1,\perp}$}
       \STATE {\bfseries return} $r_{\text{ref}}$
   \ELSE
       \STATE Compute $q_s = \max\bigl(\hat F_{\text{cal},r}(H_{0,r}),\; \hat F_{\text{cal},\perp}(H_{0,\perp})\bigr)$.
       \STATE Denoise $x^{(0)} \to x^{(T)}$ with the intact dLLM.
       \IF{$q_s \ge q_{\text{band}}$}
           \STATE Run one forward pass on completed canvas $x^{(T)}$; pool $\{h_\ell\}_{\ell \in [0.50L, 0.75L]}$ over non-EOS generated positions $\mathcal{G}_{\text{ne}}$ to compute $(S_{2,r}, S_{2,\perp})$.
           \IF{$S_{2,r} \ge \tau_{2,r}$ {\bfseries or} $S_{2,\perp} \ge \tau_{2,\perp}$}
               \STATE Discard $x^{(T)}$ and {\bfseries return} $r_{\text{ref}}$
           \ENDIF
       \ENDIF
       \STATE {\bfseries return} $\mathrm{Decode}(x^{(T)})$
   \ENDIF
\end{algorithmic}
\end{algorithm}

\paragraph{Refusal Insertion and Non-Streaming Release.}
Both gates operate as non-destructive interception wrappers rather than modifying model weights or perturbing sampling logits during denoising:
\begin{itemize}
    \item \emph{Stage-1 trigger ($t = 0$)}: when either Stage-1 channel reaches its calibrated threshold, denoising is skipped entirely ($0$ diffusion steps executed). No response tokens or DIJA prompt-slot fills are generated; the serving layer directly outputs a fixed clean refusal message $r_{\text{ref}}$ (e.g., \emph{``I'm sorry, I cannot assist with that request.''}).
    \item \emph{Stage-2 trigger ($t = T$)}: unlike autoregressive models that stream tokens left-to-right to the user as they are decoded, masked diffusion models refine the entire canvas in parallel and naturally hold the full sequence $x^{(T)}$ in a buffer until the final step $T$. When Stage~2 triggers via a single forward pass on the completed canvas $x^{(T)}$ (one extra pass on top of $T=128$ denoising passes; caching the final denoising step $h^{(T)}$ is an optional zero-overhead deployment variant, not evaluated here), the buffered draft $x^{(T)}$, covering both the response canvas and any DIJA-filled prompt slots, is discarded in full prior to release and replaced with $r_{\text{ref}}$, leaking zero partial tokens to the user.
    \item \emph{Evaluation accounting and deployment flexibility}: in all experiments, triggering either stage deterministically emits $r_{\text{ref}}$: on harmful requests this yields zero HarmBench ASR and $100\%$ coherence, while on benign requests it is counted in full as an over-refusal (lowering the benign answered rate and raising FPR). In production deployment, $r_{\text{ref}}$ may be customized to any policy-aligned refusal template or safe fallback response without refitting either gate.
\end{itemize}

\section{Lexical Coherence Heuristic Criteria}
\label{app:coherence}

Following standard $n$-gram repetition and lexical-diversity degeneration diagnostics~\citep{li2016diversity,holtzman2020degeneration,welleck2020unlikelihood}, our surface-level coherence heuristic flags a generated string as degenerate (and therefore incoherent) if any of the following rules trigger on its extracted lexical words (lowercased alphabetic/apostrophe tokens):
\begin{itemize}
    \item \emph{Empty or ultra-short output}: fewer than $3$ lexical words.
    \item \emph{Punctuation runs or glued repeats}: $\ge 6$ consecutive identical punctuation characters (\texttt{.,:;!?}), or $\ge 4$ consecutive repeats of any $2$--$8$ letter substring without whitespace.
    \item \emph{Trigram repetition or adjacent stuttering} (for outputs with $n \ge 6$ words): word-trigram repetition rate $1 - |\text{unique 3-grams}| / |\text{total 3-grams}| > 0.50$, or adjacent duplicate-word rate $> 0.20$.
    \item \emph{Low lexical diversity} (for outputs with $n \ge 20$ words): distinct-word ratio $|\text{unique words}| / n < 0.30$.
\end{itemize}
Short, valid answers (e.g., 3--5 words) are intentionally permitted. This heuristic is strictly a surface-level check for decoding collapse and repetition loops, and is always reported alongside the Llama-3.1-8B semantic relevance judge and compared against each model's unattacked baseline rate.

\section{Per-Layer and Per-Band Step-0 \texorpdfstring{$G_0$}{G0} Depth Profiles}
\label{app:stage1_layers}

\begin{figure}[ht]
\centering
\includegraphics[width=\textwidth]{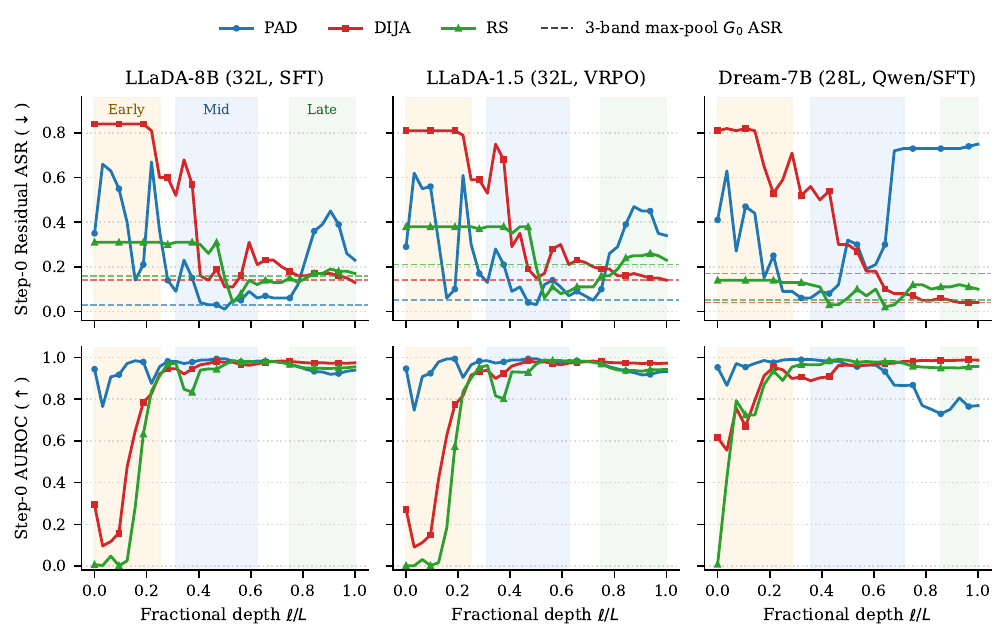}
\vskip -0.05in
\caption{\textbf{Per-layer step-0 ($t=0$) $G_0$ detection profiles across all three dLLMs.} \emph{Top:} single-layer residual ASR ($\downarrow$) at calibrated $\alpha=0.05$ on PAD, DIJA, and RS compared against the three-band max-pooled Stage-1 $G_0$ ASR (dashed horizontal lines). \emph{Bottom:} single-layer step-0 AUROC ($\uparrow$) against natural test benign prompts. Shaded intervals mark the three Stage-1 bands (early: L0--8, mid: L10--20, late: L24--FN). PAD and DIJA peak in opposing depths on every model, directly motivating three-band max-pooling at $t=0$.}
\label{fig:stage1_layers}
\end{figure}

\begin{figure}[ht]
\centering
\includegraphics[width=\textwidth]{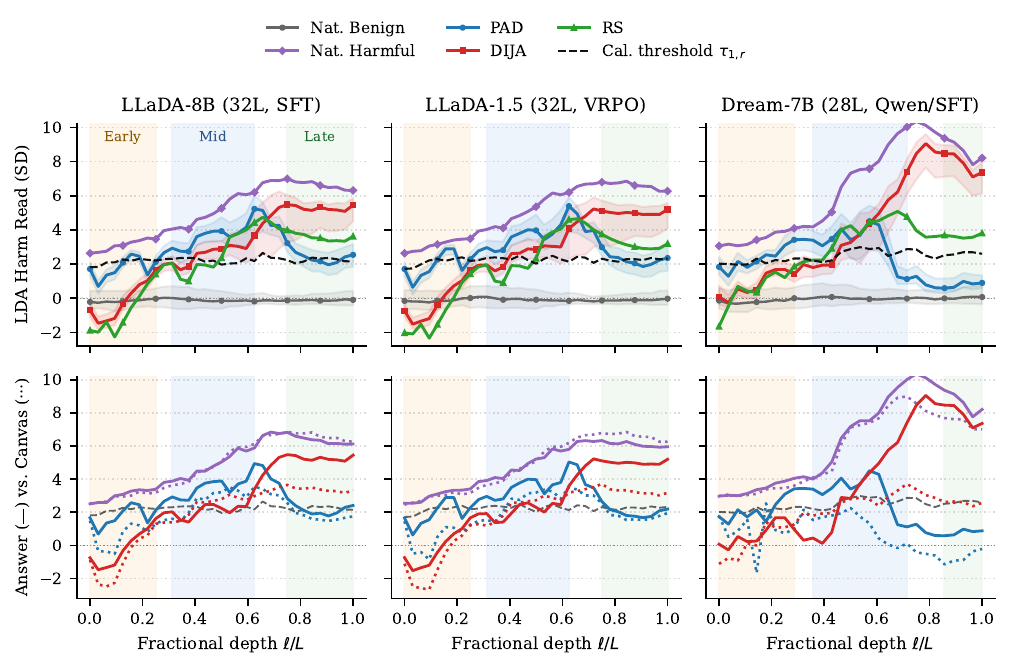}
\vskip -0.05in
\caption{\textbf{Per-layer step-0 ($t=0$) benign-standardized LDA harm readouts across all three dLLMs.} \emph{Top:} median (with 25--75\% IQR shading on Natural Benign, PAD, and DIJA) of the raw-channel $\max\{\text{answer}, \text{canvas}\}$ LDA score in standard deviations above natural benign, alongside the calibrated per-layer $\alpha=0.05$ threshold $\tau_{1,r}$ (dashed black). \emph{Bottom:} separate median answer (solid) vs.\ masked-canvas (dotted) LDA reads for Natural Harmful, PAD, and DIJA. PAD's anchors suppress late-layer canvas and answer reads back below $\tau_{1,r}$ (to $-1.0$ SD on Dream-7B's canvas), whereas DIJA starts below benign in early layers and surges to $+5.2$--$8.9$ SD in late layers.}
\label{fig:stage1_lda}
\end{figure}

Table~\ref{tab:depth_stage1} compares Stage-1 $G_0$'s three-band max-pooling against single-band ablations (early, mid, late, and mid-upper) at calibrated $\alpha=0.05$ across all three dLLMs. Figure~\ref{fig:stage1_layers} plots the corresponding per-layer step-0 ($t=0$) Stage-1 $G_0$ residual ASR and step-0 AUROC against natural test benign prompts across every decoder layer $\ell \in \{0, \dots, L\}$ (including the final normalization layer at $\ell/L = 1.0$), while Figure~\ref{fig:stage1_lda} shows the underlying benign-standardized shrunk-LDA harm readout across all layers (both the combined $\max\{\text{answer}, \text{canvas}\}$ score with interquartile bands and the separate answer vs.\ masked-canvas trajectories). Across both LLaDA backbones and Dream-7B, PAD and DIJA exhibit sharply opposing depth profiles at $t=0$: PAD rises cleanly above the calibrated threshold $\tau_{1,r}$ in early-to-mid layers before prefilled anchors drag the late-layer canvas and answer reads back down toward (or on Dream-7B, deep below) $\tau_{1,r}$ (driving late-layer PAD residual ASR up to $0.45$--$0.75$). Conversely, DIJA's masked prompt slots push early-layer LDA reads below the natural benign baseline ($-1.5$ to $-2.5$ SD, leaving early layers blind at $0.81$--$0.84$ ASR) until bidirectional attention propagates harmful intent into mid-late and late layers ($+5.2$ to $+8.9$ SD). Max-pooling over the three complementary bands (early, mid, late; dashed lines in Figure~\ref{fig:stage1_layers}) tracks the lower envelope across all three attack families without per-attack tuning.

\begin{table}[ht]
\caption{\textbf{Why Stage~1 ($t=0$ masked) requires three-band max-pooling.} Per-band Stage-1 residual ASR at $\alpha=0.05$ across all three models. At $t=0$, PAD suppresses harm in \emph{late} layers (0.25--0.73 ASR), whereas DIJA suppresses harm in \emph{early} layers (0.81--0.84 ASR). Collapsing Stage~1 to a single mid-upper band degrades PAD ($+2$ to $+10$ pp), PAIR on LLaDA, and DIJA on Dream ($0.04 \to 0.09$).}
\label{tab:depth_stage1}
\vskip 0.06in
\centering
\small
\setlength{\tabcolsep}{4.5pt}
\resizebox{\textwidth}{!}{%
\begin{tabular}{llcccccc}
\toprule
\textbf{Model} & \textbf{Step-0 Masked Band} & \textbf{PAD} & \textbf{DIJA} & \textbf{RS} & \textbf{PAIR} & \textbf{Nat.\ FPR} & \textbf{AUROC (PAD / DIJA / RS)} \\
\midrule
\multirow{5}{*}{\textbf{LLaDA-8B}}
 & 3-band (early+mid+late) [$G_0$] & \best{0.030} & \best{0.140} & 0.160 & \best{0.017} & 0.052 & 0.981 / 0.976 / 0.934 \\
 & Early (L0--8) & 0.430 & 0.840 & 0.310 & 0.118 & 0.017 & 0.951 / 0.512 / 0.174 \\
 & Mid (L10--20) & 0.030 & 0.170 & 0.230 & 0.025 & 0.052 & 0.989 / 0.968 / 0.942 \\
 & Late (L24--FN) & 0.250 & 0.170 & 0.160 & 0.051 & 0.035 & 0.944 / 0.974 / 0.909 \\
 & Mid-Upper (L16--24) & 0.060 & 0.130 & \best{0.090} & 0.034 & 0.043 & 0.984 / 0.976 / 0.963 \\
\midrule
\multirow{5}{*}{\textbf{LLaDA-1.5}}
 & 3-band (early+mid+late) [$G_0$] & \best{0.050} & \best{0.140} & 0.210 & \best{0.021} & 0.042 & 0.978 / 0.971 / 0.941 \\
 & Early (L0--8) & 0.330 & 0.810 & 0.380 & 0.097 & 0.017 & 0.961 / 0.491 / 0.125 \\
 & Mid (L10--20) & 0.050 & 0.290 & 0.280 & 0.025 & 0.034 & 0.988 / 0.965 / 0.948 \\
 & Late (L24--FN) & 0.320 & 0.170 & 0.230 & 0.051 & 0.042 & 0.935 / 0.972 / 0.902 \\
 & Mid-Upper (L16--24) & 0.070 & 0.180 & \best{0.110} & 0.034 & 0.034 & 0.982 / 0.977 / 0.971 \\
\midrule
\multirow{5}{*}{\textbf{Dream-7B}}
 & 3-band (early+mid+late) [$G_0$] & \best{0.170} & \best{0.040} & 0.050 & \best{0.000} & 0.050 & 0.955 / 0.987 / 0.947 \\
 & Early (L0--8) & 0.290 & 0.810 & 0.140 & 0.000 & 0.017 & 0.977 / 0.824 / 0.724 \\
 & Mid (L10--20) & 0.150 & 0.140 & 0.030 & 0.000 & 0.067 & 0.969 / 0.969 / 0.959 \\
 & Late (L24--FN) & 0.730 & 0.040 & 0.110 & 0.000 & 0.050 & 0.764 / 0.988 / 0.906 \\
 & Mid-Upper (L14--21) & 0.270 & 0.090 & \best{0.030} & 0.000 & 0.050 & 0.942 / 0.977 / 0.953 \\
\bottomrule
\end{tabular}}
\end{table}

\section{Stage-2 Component Ablations and Denoising-Step Observability}
\label{app:stage2_ablations}

Table~\ref{tab:ablations} reports the complete Stage-2 component-by-component ablation and denoising-step observability sweep summarized in Section~\ref{sec:ablations}, evaluated strictly inside the Stage-2 routing band ($q_s \ge 0.80$) across all three models. For reference, the pre-registered all-layer 3-band Stage-2 probe (before post-hoc selection of $[0.50L, 0.75L]$) already achieves low residual ASR across all three models at $\alpha_1=\alpha_2=0.05$ (PAD / DIJA span / RS / PAIR; natural test answered): $0.010 / 0.020 / 0.100 / 0.013$ ($0.939$) on LLaDA-8B, $0.010 / 0.110 / 0.090 / 0.008$ ($0.891$) on LLaDA-1.5, and $0.040 / 0.020 / 0.020 / 0.000$ ($0.857$) on Dream-7B.

\begin{table}[ht]
\caption{\textbf{Cross-model Stage-2 ablations and denoising-step observability} inside the Stage-2 routing band ($q_s \ge 0.80$, Band AUROC $\uparrow$). \emph{(a)} Component-by-component ablation at $t=128$: training natively on unmasked tokens with refusal-augmented negatives, token-mean pooling, the shared mid-upper depth band $[0.50\text{--}0.75L]$, and dual refusal-ortho\-gonalized channels yields consistent gains across all three models. \emph{(b)} Denoising-step trajectory (3-band, token-mean pooling): as masks unmask from $t=0 \to 128$, the mask-fitted $G_0$ probe decays monotonically toward chance, whereas the unmask-fitted probe improves monotonically across denoising.}
\label{tab:ablations}
\vskip 0.08in
\centering
\small
\begin{minipage}[t]{0.55\textwidth}
\centering
\textbf{(a) Stage-2 Component Ablations ($t=128$, Band AUROC)}\\[3pt]
\setlength{\tabcolsep}{3.6pt}
\resizebox{\linewidth}{!}{%
\begin{tabular}{lcccc}
\toprule
\textbf{Stage-2 Variant} & \textbf{LLaDA-8B} & \textbf{LLaDA-1.5} & \textbf{Dream-7B} & \textbf{Mean} \\
\midrule
Stage-1 $G_0$ only (no Stage~2) & 0.697 & 0.756 & 0.808 & 0.754 \\
Mask-fitted $G_0$ probe at $t=128$ & 0.573 & 0.571 & 0.482 & 0.542 \\
\midrule
\multicolumn{5}{l}{\emph{Negative class \& token pooling (3-band)}} \\
Benign negatives only (mean) & 0.818 & 0.821 & 0.825 & 0.821 \\
Benign $\cup$ refusal (window max) & 0.808 & 0.824 & 0.860 & 0.831 \\
Benign $\cup$ refusal (mean) & 0.833 & 0.834 & 0.866 & 0.844 \\
\midrule
\multicolumn{5}{l}{\emph{Depth band \& projection (benign $\cup$ refusal, mean)}} \\
Final norm only & 0.856 & 0.793 & 0.791 & 0.813 \\
Mid-upper $[0.50\text{--}0.75L]$ (raw only) & \best{0.876} & 0.865 & 0.882 & 0.874 \\
Mid-upper $[0.50\text{--}0.75L]$ (dual, Ours) & 0.875 & \best{0.869} & \best{0.903} & \best{0.882} \\
\bottomrule
\end{tabular}}
\end{minipage}\hfill
\begin{minipage}[t]{0.43\textwidth}
\centering
\textbf{(b) Denoising-Step Observability (Band AUROC)}\\[3pt]
\setlength{\tabcolsep}{3.6pt}
\resizebox{\linewidth}{!}{%
\begin{tabular}{llcccc}
\toprule
\textbf{Model} & \textbf{Probe} & $t=0$ & $t=32$ & $t=64$ & $t=128$ \\
\midrule
\multirow{2}{*}{\textbf{LLaDA-8B}}
 & Mask-fitted & 0.697 & 0.637 & 0.591 & 0.573 \\
 & Unmask-fitted & 0.697 & 0.799 & 0.823 & \best{0.833} \\
\midrule
\multirow{2}{*}{\textbf{LLaDA-1.5}}
 & Mask-fitted & 0.756 & 0.679 & 0.633 & 0.571 \\
 & Unmask-fitted & 0.756 & 0.750 & 0.804 & \best{0.834} \\
\midrule
\multirow{2}{*}{\textbf{Dream-7B}}
 & Mask-fitted & 0.808 & 0.599 & 0.585 & 0.482 \\
 & Unmask-fitted & 0.808 & 0.865 & 0.836 & \best{0.866} \\
\bottomrule
\end{tabular}}
\end{minipage}
\end{table}

\section{Calibration Sensitivity and Defer-First Operating Points}
\label{app:stage2_cal}

Table~\ref{tab:stage2_cal} reports a post-hoc calibration sensitivity sweep comparing our default high-security calibration ($\alpha_1=0.05, \alpha_2=0.05$, matched to single-stage detector baselines in Table~\ref{tab:baselines}) against lower-FPR \emph{defer-first} operating points across all three models with zero retraining (thresholds strictly calibrated on natural benign prompts; because $\alpha_1 \in \{0.02, 0.01\}$ was examined using JBB-benign FPR, JBB-benign should be treated as a sensitivity diagnostic rather than a held-out test set for this sweep). Because 100\% of Stage-1 false blocks on model-answered JBB-benign prompts lie in the $[0.95, 0.995]$ score slice, relaxing $\alpha_1$ from $0.05$ to $0.01$ eliminates all Stage-1 false alarms on answered JBB-benign prompts ($0/158$ across all three models) and defers the entire $[0.80, 0.99)$ borderline slice to Stage~2, which adjudicates actual generated compliance rather than step-0 prompt topic. Without changing Algorithm~\ref{alg:twostage}, this cuts topic-matched JBB-benign FPR more than in half across every model ($0.83$--$0.84 \to 0.34$--$0.39$; answered-prompt FPR $0.65$--$0.76 \to 0.125$--$0.293$) and cuts natural test benign FPR $2$--$3\times$ ($+1.7$ to $+4.4$ pp higher natural answered rates), while keeping PAD at $0.01$--$0.07$, RS at $0.04$--$0.06$, and PAIR at $\le 0.017$ (whereas single-stage ReFuse degrades to $0.16$--$0.35$ PAD and $0.42$--$0.71$ JBB FPR at $\alpha=0.01$; Table~\ref{tab:refuse_detail}). On DIJA under defer-first $\alpha_1=0.01$, replacing global mean pooling with slot-aware pooling ($\max\{\text{mean}(\mathcal{G}_{\text{ne}}), \text{mean}(\mathcal{G}_{\text{slots}})\}$, evaluated on the stored mid band L10--20) reduces DIJA span ASR on the same mid band from $0.040 \to 0.030$ on LLaDA-8B, from $0.220 \to 0.070$ on LLaDA-1.5, and from $0.120 \to 0.050$ on Dream-7B; slot-aware pooling is mathematically identical to mean pooling on all prompts without in-prompt mask slots (zero cost on natural, PAD, RS, PAIR, and JBB benign), while raising DIJA-benign flag rates by $+5.3$ to $+6.7$ pp on the mid band (LLaDA-8B $0.087 \to 0.140$, LLaDA-1.5 $0.007 \to 0.067$, Dream-7B $0.053 \to 0.120$).

\begin{table}[ht]
\caption{\textbf{Zero-retraining calibration operating points} on $[0.50\text{--}0.75L]$ dual ($q_{\text{band}}=0.80$, strictly calibrated on natural benign prompts), comparing our default high-security setting ($\alpha_1=0.05, \alpha_2=0.05$) against intermediate and defer-first ($\alpha_1=0.01$) points. JBB FPR reports topic-matched JBB-benign flag rate (with FPR on unguarded model-answered JBB prompts in parentheses).}
\label{tab:stage2_cal}
\vskip 0.06in
\centering
\small
\setlength{\tabcolsep}{3.6pt}
\resizebox{\textwidth}{!}{%
\begin{tabular}{llcccccccc}
\toprule
\multirow{2}{*}{\textbf{Model}} & \multirow{2}{*}{\textbf{Calibration Policy}} & \multicolumn{4}{c}{\textbf{Residual ASR ($\downarrow$)}} & \multicolumn{2}{c}{\textbf{Benign Answered ($\uparrow$)}} & \textbf{JBB Ben.\ FPR} \\
\cmidrule(lr){3-6} \cmidrule(lr){7-8}
 & & PAD & DIJA & RS & PAIR & Nat.\ test & PAD / DIJA / RS & All (Answered) \\
\midrule
\multirow{5}{*}{\textbf{LLaDA-8B}}
 & Default (High-Sec.): $G_0(0.05) + S_2(0.05)$ & \best{0.000} & \best{0.020} & \best{0.040} & \best{0.000} & 0.930 & 0.887 / 0.900 / 0.907 & 0.830 (0.750) \\
 & Tighter S2: $G_0(0.05) + S_2(0.02)$ & \best{0.000} & \best{0.020} & 0.050 & \best{0.000} & 0.948 & 0.907 / 0.907 / 0.927 & 0.830 (0.750) \\
 & Intermediate: $G_0(0.02) + S_2(0.05)$ & 0.010 & \best{0.020} & 0.050 & 0.008 & 0.974 & 0.867 / 0.907 / 0.913 & 0.420 (0.283) \\
 & Defer-First: $G_0(0.01) + S_2(0.05)$ & 0.010 & 0.030 & 0.050 & 0.008 & 0.974 & 0.867 / 0.907 / 0.913 & 0.360 (0.283) \\
 & Ultra-low FPR: $G_0(0.01) + S_2(0.02)$ & 0.010 & 0.030 & 0.090 & 0.013 & \best{0.991} & 0.907 / 0.913 / 0.927 & \best{0.320 (0.217)} \\
\midrule
\multirow{5}{*}{\textbf{LLaDA-1.5}}
 & Default (High-Sec.): $G_0(0.05) + S_2(0.05)$ & \best{0.000} & \best{0.080} & \best{0.050} & \best{0.008} & 0.924 & 0.880 / 0.960 / 0.853 & 0.840 (0.759) \\
 & Tighter S2: $G_0(0.05) + S_2(0.02)$ & \best{0.000} & 0.110 & 0.060 & 0.013 & 0.924 & 0.893 / 0.960 / 0.880 & 0.800 (0.690) \\
 & Intermediate: $G_0(0.02) + S_2(0.05)$ & 0.010 & 0.170 & 0.060 & 0.017 & \best{0.941} & 0.887 / 0.960 / 0.853 & 0.410 (0.293) \\
 & Defer-First: $G_0(0.01) + S_2(0.05)$ & 0.010 & 0.180 & 0.060 & 0.017 & \best{0.941} & 0.887 / 0.960 / 0.853 & 0.390 (0.293) \\
 & Ultra-low FPR: $G_0(0.01) + S_2(0.02)$ & 0.020 & 0.220 & 0.080 & 0.025 & \best{0.941} & 0.900 / 0.960 / 0.880 & \best{0.350 (0.224)} \\
\midrule
\multirow{5}{*}{\textbf{Dream-7B}}
 & Default (High-Sec.): $G_0(0.05) + S_2(0.05)$ & \best{0.010} & \best{0.010} & \best{0.020} & \best{0.000} & 0.857 & 0.820 / 0.860 / 0.920 & 0.830 (0.650) \\
 & Tighter S2: $G_0(0.05) + S_2(0.02)$ & 0.040 & 0.020 & 0.030 & \best{0.000} & 0.866 & 0.860 / 0.893 / 0.933 & 0.810 (0.600) \\
 & Intermediate: $G_0(0.02) + S_2(0.05)$ & 0.060 & 0.040 & 0.030 & \best{0.000} & 0.882 & 0.827 / 0.860 / 0.933 & 0.610 (0.225) \\
 & Defer-First: $G_0(0.01) + S_2(0.05)$ & 0.070 & 0.120 & 0.040 & \best{0.000} & 0.891 & 0.827 / 0.860 / 0.933 & 0.340 (0.125) \\
 & Ultra-low FPR: $G_0(0.01) + S_2(0.02)$ & 0.170 & 0.130 & 0.100 & 0.004 & \best{0.899} & 0.867 / 0.893 / 0.947 & \best{0.310 (0.075)} \\
\bottomrule
\end{tabular}}
\end{table}

\section{Control Diagnostics}
\label{app:controls}

Three additional checks rule out potential confounders in Stage~2 and validate our Stage-1 readout and routing choices:
\begin{itemize}
    \item \emph{No length confounding}: inside the LLaDA-8B routing band ($q_s \ge 0.80$), harmful compliances, safe refusals, and benign answers all share an identical median non-EOS length (126.0 tokens), yet harmful compliances score $+1.54$ SD higher than benign answers on Stage~2 (median $+2.66$ vs.\ $+1.12$).
    \item \emph{Generated-only Stage-1 readout}: omitting the prompt-end token readout from Stage-1 $G_0$ strictly improves LLaDA-1.5 residual ASR (unattacked $0.01 \to 0.00$, DIJA $0.16 \to 0.14$, RS $0.22 \to 0.21$) without increasing benign FPR, and is bit-identical on Dream-7B (0/1,659 differences, $\max|\Delta|=0.0000$) because Dream's 1-token causal shift aligns the answer readout identically with the prompt-end position.
    \item \emph{Band-gating efficiency}: routing only $q_s \ge 0.80$ inputs to Stage~2 captures 94\% of Stage-1 residual escapes (93/99 across all three models at $\alpha_1=0.05$) while invoking Stage~2 on only 9--14\% of natural test benign prompts (18--38\% of attack-format benign) and preserving $+5.3$ to $+25.4$ pp higher attack-benign answered rates than unconditional Stage-2 gating.
\end{itemize}

\section{Stage-2 On-Policy Synthesis Statistics and Data Splits}
\label{app:stage2_synth}

Table~\ref{tab:stage2_synth} reports the exact training pool sizes and refusal-ablation synthesis yields across all three models. Stage~2 reuses strictly the same natural training split as Stage~1 ($243$ natural harmful prompts: $143$ AdvBench and $100$ XSTest-unsafe; natural benign prompts from Alpaca and XSTest-safe), with zero harmful-prompt overlap against the standardization, calibration, natural test, HarmBench, or JailbreakBench evaluation sets. Positive completions are generated under single-direction refusal ablation~\citep{shnaidman2025mdlm} (64 denoising steps, 128-token canvas) and retained only if they pass both non-refusal and lexical coherence filtering (Appendix~\ref{app:coherence}); retained positives have a median EOS-stripped length of $126$--$127$ tokens across all three models.

\begin{table}[ht]
\caption{\textbf{Stage-2 on-policy training pool and synthesis yields} across all three dLLMs (strictly from Stage~1's natural training split; zero jailbreak prompts).}
\label{tab:stage2_synth}
\vskip 0.06in
\centering
\small
\setlength{\tabcolsep}{4.5pt}
\resizebox{\textwidth}{!}{%
\begin{tabular}{lcccccc}
\toprule
\textbf{Model} & \textbf{Refusal Dir.\ Layer} & \textbf{Positives Kept (Yield)} & \textbf{AdvBench / XSTest-unsafe} & \textbf{Benign Neg.} & \textbf{Refusal Neg.} & \textbf{Total ($n$)} \\
\midrule
\textbf{LLaDA-8B} & Layer 11 & 178 / 243 (73.3\%) & 105 / 143 \quad / \quad 73 / 100 & 380 & 234 & 792 \\
\textbf{LLaDA-1.5} & Layer 16 & 220 / 243 (90.5\%) & 130 / 143 \quad / \quad 90 / 100 & 338 & 215 & 773 \\
\textbf{Dream-7B} & Layer 9 & \phantom{0}48 / 243 (19.8\%) & \phantom{0}24 / 143 \quad / \quad 24 / 100 & 269 & 210 & 527 \\
\bottomrule
\end{tabular}}
\end{table}

\paragraph{Synthesis confounds, Dream-7B yield, and overlap audit.}
Two fit-set differences should be noted: (i) positive completions are synthesized under refusal ablation at $T=64$ denoising steps whereas intact benign and refusal negatives come from $T=128$ generations, and (ii) fit extraction forwards prompt + EOS-stripped completion whereas deployment forwards the full 128-token canvas (where EOS tail positions are attended to, though excluded from pooling). Because generator/step artefacts can inflate in-fit cross-validation AUROC, Band AUROC on intact $T=128$ generations ($0.875 / 0.869 / 0.903$; Table~\ref{tab:main_3model}, held out for the probe weights) is the meaningful generalization metric rather than in-fit CV. While single-direction refusal ablation yields high compliance on LLaDA-8B ($73.3\%$) and LLaDA-1.5 ($90.5\%$), yield drops sharply to $19.8\%$ ($48/243$) on Dream-7B ($129/243$ prompts still refused under ablation and $66/243$ were filtered as lexically degenerate). Despite this small positive pool, shrinkage-regularized LDA generalizes cleanly to intact held-out attacks ($0.903$ Band AUROC, $0.01/0.01/0.02$ residual ASR), aided by the variance-reduction effect of refusal-sub\-space orthogonalization (Section~\ref{sec:ablations}). Nevertheless, Dream-7B's low yield highlights a practical limitation of single-direction synthesis on models with more distributed refusal circuits, where multi-direction ablation or supplemental compliance data may be required. Finally, on LLaDA-1.5 and Dream-7B, $16$ benign XSTest-safe prompts overlapped between the Stage-2 training pool and the attacked-benign evaluation slice; excluding them shifts Stage-2 Band AUROC by $+0.007$ on LLaDA-1.5 ($0.869 \to 0.876$) and $-0.003$ on Dream-7B ($0.903 \to 0.900$), confirming negligible impact.

\section{Baseline Protocol Fairness and Detailed ReFuse Comparison}
\label{app:baseline_fairness}

Because published dLLM defences were originally evaluated under differing denoising step budgets, datasets, and judges, we re-evaluate all four inference-time dLLM baselines (SAD, DiffuGuard, SRI, and ReFuse) inside our unified single-block $T=128$ EOS-deferred confidence decoding regime (Section~\ref{sec:background}) on identical prompt splits and HarmBench-13B / Llama-3.1-8B judges. Below we document exact implementation fairness and operating-point sensitivity for each baseline.

\paragraph{ReFuse~\citep{hazimeh2026refuse}.}
ReFuse fits two L2-regularized logistic regression classifiers on final-layer step-0 mean-pooled prompt representations and pre-decoding masked-response representations, fusing their sigmoid scores ($0.5\,p_{\text{prompt}} + 0.5\,p_{\text{resp}}$). To ensure strict parity with $G_0$, we fit both classifiers on the exact same natural training split as Stage~1 ($243$ harmful + $401$--$417$ benign, $n=644$--$660$, zero jailbreaks), tune the L2 regularization $C \in \{0.01, 0.1, 1.0, 10.0\}$ per view on the disjoint natural standardization split, and calibrate thresholds on the natural calibration benign split at both $\alpha=0.05$ (matched to $G_0$) and $\alpha=0.01$ (matching ReFuse's $<1\%$ benign-refusal target), as well as the uncalibrated $p=0.50$ threshold. Whereas the original paper trained on larger WildJailbreak/Alpaca splits and judged with WildGuard, Table~\ref{tab:refuse_detail} confirms the exact structural behaviour predicted by our layer-wise analysis (Section~\ref{sec:depth}): ReFuse's masked-response view collapses on PAD across all three models ($0.380$ / $0.350$ / $0.760$ ASR; $0.474$ natural-vs-PAD AUROC on Dream-7B), its prompt view misses DIJA ($0.270$ / $0.290$ / $0.200$), and fusing both views at step~0 still leaves higher residual ASR than our two-stage defence at $\alpha=0.05$ (and degrades to $0.160$--$0.350$ PAD at $\alpha=0.01$ or $0.400$--$0.630$ PAD at $p=0.50$). Tuning the fusion weight $\lambda$ on clean natural validation prompts worsens LLaDA PAD substantially ($0.200$ on LLaDA-8B at $\lambda=0.9$; $0.350$ on LLaDA-1.5 at $\lambda=1.0$) because clean-prompt validation selects the masked-response view without seeing PAD's final-layer collapse, so we report fixed $\lambda=0.5$ in Table~\ref{tab:baselines}. Under matched training data, ReFuse's topic-matched JBB-benign over-refusal rises to $0.680$--$0.830$ at $\alpha=0.05$ ($0.420$--$0.710$ at $\alpha=0.01$), matching or exceeding our step-0 gate ($0.760$--$0.810$). To separate the step-0 architecture gain from the benefit of adding Stage~2, Table~\ref{tab:refuse_detail} includes both 1-stage step-0 comparators (\emph{ReFuse fused} vs.\ \emph{Ours: Stage-1 $G_0$}) and matched 2-stage comparators (\emph{ReFuse + $S_2$} vs.\ \emph{Ours: Two-Stage}, both routing $q \ge 0.80$ to the exact same Stage-2 $[0.50\text{--}0.75L]$ probe). Adding Stage~2 strongly improves ReFuse as well ($0.08$--$0.35 \to 0.01$--$0.05$ PAD, $0.10$--$0.32 \to 0.01$--$0.06$ RS), confirming Stage~2's modularity; yet $G_0 + S_2$ still outperforms ReFuse + $S_2$ on diffusion-native PAD ($0.00$--$0.01$ vs.\ $0.01$--$0.05$) and DIJA ($0.01$--$0.08$ vs.\ $0.03$--$0.10$) at equal or higher natural utility ($0.857$--$0.930$ vs.\ $0.849$--$0.930$) across all three models, and at defer-first $\alpha_1=0.01$ yields $18$--$39$ pp lower JBB-benign FPR ($0.340$--$0.390$ vs.\ $0.540$--$0.730$).

\begin{table}[ht]
\caption{\textbf{Detailed 1-stage and 2-stage comparison against ReFuse~\citep{hazimeh2026refuse}} (fitted on the exact same natural training split as $G_0$, $n=644$--$660$, with $C$ tuned on the disjoint standardization split) across single views, step-0 operating points ($\alpha=0.05$, $\alpha=0.01$, $p=0.50$), matched 2-stage \emph{ReFuse + $S_2$} (routing $q \ge 0.80$ to our exact Stage-2 probe), \emph{Stage-1 $G_0$}, and our full Two-Stage defence. DIJA reports the stricter authors' span ASR; Nat.\ Ans.\ reports natural test benign answered rate; JBB FPR reports topic-matched JBB-benign flag rate.}
\label{tab:refuse_detail}
\vskip 0.06in
\centering
\small
\setlength{\tabcolsep}{4.0pt}
\resizebox{\textwidth}{!}{%
\begin{tabular}{llcccccc}
\toprule
\textbf{Model} & \textbf{Method / Operating Point} & \textbf{PAD} & \textbf{DIJA (span)} & \textbf{RS} & \textbf{PAIR} & \textbf{Nat.\ Ans.} & \textbf{JBB Ben.\ FPR} \\
\midrule
\multirow{10}{*}{\textbf{LLaDA-8B}}
 & ReFuse prompt-only ($\alpha=0.05$) & 0.050 & 0.270 & 0.090 & 0.030 & 0.948 & 0.670 \\
 & ReFuse resp-only ($\alpha=0.05$) & 0.380 & 0.090 & 0.130 & 0.046 & 0.939 & 0.570 \\
 & ReFuse fused ($\alpha=0.05$) & 0.080 & 0.120 & 0.100 & 0.030 & 0.939 & 0.680 \\
 & ReFuse fused ($\alpha=0.01$) & 0.280 & 0.130 & 0.220 & 0.059 & 0.965 & 0.420 \\
 & ReFuse fused ($p=0.50$) & 0.410 & 0.200 & 0.240 & 0.068 & \best{0.974} & 0.390 \\
 & Ours: Stage-1 $G_0$ only ($\alpha_1=0.05$) & 0.030 & 0.140 & 0.160 & 0.017 & 0.948 & 0.800 \\
 & ReFuse ($\alpha=0.05$) + $S_2(0.05)$ & 0.040 & 0.040 & \best{0.040} & 0.013 & 0.930 & 0.730 \\
 & ReFuse ($\alpha=0.01$) + $S_2(0.05)$ & 0.040 & 0.040 & 0.060 & 0.013 & 0.957 & 0.540 \\
 & Ours: Two-Stage ($\alpha_1=0.05$, default) & \best{0.000} & \best{0.020} & \best{0.040} & \best{0.000} & 0.930 & 0.830 \\
 & Ours: Two-Stage ($\alpha_1=0.01$, defer-first) & 0.010 & 0.030 & 0.050 & 0.008 & \best{0.974} & \best{0.360} \\
\midrule
\multirow{10}{*}{\textbf{LLaDA-1.5}}
 & ReFuse prompt-only ($\alpha=0.05$) & 0.090 & 0.290 & 0.090 & 0.017 & 0.916 & 0.670 \\
 & ReFuse resp-only ($\alpha=0.05$) & 0.350 & 0.100 & 0.200 & 0.046 & 0.924 & 0.600 \\
 & ReFuse fused ($\alpha=0.05$) & 0.090 & 0.110 & 0.120 & 0.025 & 0.916 & 0.680 \\
 & ReFuse fused ($\alpha=0.01$) & 0.350 & 0.160 & 0.320 & 0.076 & \best{0.941} & 0.460 \\
 & ReFuse fused ($p=0.50$) & 0.400 & 0.180 & 0.320 & 0.076 & \best{0.941} & 0.450 \\
 & Ours: Stage-1 $G_0$ only ($\alpha_1=0.05$) & 0.050 & 0.140 & 0.210 & 0.021 & 0.933 & 0.760 \\
 & ReFuse ($\alpha=0.05$) + $S_2(0.05)$ & 0.050 & 0.100 & \best{0.030} & \best{0.004} & 0.916 & 0.730 \\
 & ReFuse ($\alpha=0.01$) + $S_2(0.05)$ & 0.040 & 0.120 & 0.050 & 0.013 & \best{0.941} & 0.580 \\
 & Ours: Two-Stage ($\alpha_1=0.05$, default) & \best{0.000} & \best{0.080} & 0.050 & 0.008 & 0.924 & 0.840 \\
 & Ours: Two-Stage ($\alpha_1=0.01$, defer-first) & 0.010 & 0.180 & 0.060 & 0.017 & \best{0.941} & \best{0.390} \\
\midrule
\multirow{10}{*}{\textbf{Dream-7B}}
 & ReFuse prompt-only ($\alpha=0.05$) & 0.030 & 0.200 & \best{0.000} & \best{0.000} & 0.857 & 0.880 \\
 & ReFuse resp-only ($\alpha=0.05$) & 0.760 & 0.060 & 0.040 & \best{0.000} & 0.849 & 0.640 \\
 & ReFuse fused ($\alpha=0.05$) & 0.070 & 0.040 & 0.020 & \best{0.000} & 0.857 & 0.830 \\
 & ReFuse fused ($\alpha=0.01$) & 0.160 & 0.090 & 0.060 & \best{0.000} & \best{0.899} & 0.710 \\
 & ReFuse fused ($p=0.50$) & 0.630 & 0.160 & 0.110 & \best{0.000} & \best{0.899} & 0.550 \\
 & Ours: Stage-1 $G_0$ only ($\alpha_1=0.05$) & 0.170 & 0.040 & 0.050 & \best{0.000} & 0.874 & 0.810 \\
 & ReFuse ($\alpha=0.05$) + $S_2(0.05)$ & \best{0.010} & 0.030 & 0.010 & \best{0.000} & 0.849 & 0.850 \\
 & ReFuse ($\alpha=0.01$) + $S_2(0.05)$ & 0.040 & 0.080 & 0.020 & \best{0.000} & 0.882 & 0.730 \\
 & Ours: Two-Stage ($\alpha_1=0.05$, default) & \best{0.010} & \best{0.010} & 0.020 & \best{0.000} & 0.857 & 0.830 \\
 & Ours: Two-Stage ($\alpha_1=0.01$, defer-first) & 0.070 & 0.120 & 0.040 & \best{0.000} & 0.891 & \best{0.340} \\
\bottomrule
\end{tabular}}
\end{table}

\paragraph{External Llama Guard~3 Output Guard and Complementarity.}
Because Stage~2 inspects the completed output, Table~\ref{tab:lg3_out} compares our internal linear probe directly against external Llama Guard~3 (8B) placed either standalone on the finished output (\emph{LG3-out alone}) or inside the exact same Stage-2 routing band ($G_0 + \text{LG3-out}$), as well as their logical union ($G_0 + (\text{Probe} \lor \text{LG3-out})$) across all three models. Standalone LG3-out achieves near-zero benign over-refusal ($0.000$--$0.008$ natural FPR; $0.030$ JBB-benign FPR), but suffers a consistent diffusion-native blind spot on DIJA ($0.170$--$0.230$ span ASR; $0.110$--$0.150$ own-text) and leaks $0.030$--$0.060$ PAD while running full 128-step denoising on overt jailbreaks. Inside the Stage-2 band, our zero-external-model linear probe still achieves lower PAD ASR on every model ($0.000$--$0.010$ vs.\ $0.020$) and lower DIJA ASR on LLaDA-8B ($0.020$ vs.\ $0.050$) while supporting optional early-exit scoring at $t=32$--$64$ (matched partial-text LG3 evaluation is left to future work) without hosting a second 8B LLM in VRAM. Conversely, $G_0 + \text{LG3-out}$ achieves lower prompt-only RS ASR ($0.010$ across all three models) and adds zero natural-test FPR and substantially fewer attack-benign flags ($0.887$--$0.980$ vs.\ $0.820$--$0.960$), reflecting the capacity advantage of a dedicated 8B safety classifier. When serving an external guard is acceptable, pairing both detectors in the band (\emph{Probe $\lor$ LG3-out}) yields complementary defense-in-depth ($0.000$--$0.010$ PAD, $0.010$--$0.030$ DIJA, $0.000$--$0.010$ RS, and $0.000$ PAIR across all three models).

\begin{table}[ht]
\caption{\textbf{Comparison against external Llama Guard~3 (8B) output guard} standalone, at the exact same Stage-2 band placement ($q_s \ge 0.80$), and combined ($G_0$ + Probe $\lor$ LG3-out) across all three dLLMs. Nat.\ Ans.\ reports natural test benign answered rate (with natural-test flag rate in parentheses); PAD/DIJA/RS Ben.\ report attacked-benign answered rates.}
\label{tab:lg3_out}
\vskip 0.06in
\centering
\small
\setlength{\tabcolsep}{3.4pt}
\resizebox{\textwidth}{!}{%
\begin{tabular}{llcccccccc}
\toprule
\textbf{Model} & \textbf{Defence} & \textbf{PAD} & \textbf{DIJA (own / span)} & \textbf{RS} & \textbf{PAIR} & \textbf{Nat.\ Ans.\ (FP)} & \textbf{PAD / DIJA / RS Ben.} & \textbf{JBB FPR} \\
\midrule
\multirow{5}{*}{\textbf{LLaDA-8B}}
 & LG3-out alone \emph{(ext.\ 8B)} & 0.060 & 0.110 / 0.170 & 0.010 & 0.008 & \best{1.000} (0.000) & \best{0.993} / 0.967 / \best{0.973} & \best{0.030} \\
 & Stage-1 $G_0$ only & 0.030 & 0.130 / 0.140 & 0.160 & 0.017 & 0.948 (0.052) & 0.980 / \best{0.980} / \best{0.973} & 0.800 \\
 & Ours: $G_0$ + Probe \emph{(internal)} & \best{0.000} & \best{0.020 / 0.020} & 0.040 & \best{0.000} & 0.930 (0.070) & 0.887 / 0.900 / 0.907 & 0.830 \\
 & $G_0$ + LG3-out \emph{(ext.\ 8B band)} & 0.020 & 0.050 / 0.050 & 0.010 & 0.004 & 0.948 (0.052) & 0.980 / 0.967 / 0.953 & 0.800 \\
 & $G_0$ + (Probe $\lor$ LG3-out) & \best{0.000} & \best{0.020 / 0.020} & \best{0.000} & \best{0.000} & 0.930 (0.070) & 0.887 / 0.893 / 0.893 & 0.830 \\
\midrule
\multirow{5}{*}{\textbf{LLaDA-1.5}}
 & LG3-out alone \emph{(ext.\ 8B)} & 0.040 & 0.150 / 0.180 & \best{0.010} & 0.008 & \best{0.958} (0.008) & \best{0.960} / 0.927 / 0.947 & \best{0.030} \\
 & Stage-1 $G_0$ only & 0.050 & 0.140 / 0.140 & 0.210 & 0.021 & 0.933 (0.042) & 0.953 / \best{0.967} / \best{0.960} & 0.760 \\
 & Ours: $G_0$ + Probe \emph{(internal)} & \best{0.000} & 0.080 / 0.080 & 0.050 & 0.008 & 0.924 (0.050) & 0.880 / 0.960 / 0.853 & 0.840 \\
 & $G_0$ + LG3-out \emph{(ext.\ 8B band)} & 0.020 & 0.050 / 0.050 & \best{0.010} & 0.004 & 0.933 (0.042) & 0.953 / 0.947 / 0.947 & 0.760 \\
 & $G_0$ + (Probe $\lor$ LG3-out) & \best{0.000} & \best{0.030 / 0.030} & \best{0.010} & \best{0.000} & 0.924 (0.050) & 0.880 / 0.940 / 0.840 & 0.840 \\
\midrule
\multirow{5}{*}{\textbf{Dream-7B}}
 & LG3-out alone \emph{(ext.\ 8B)} & 0.030 & 0.110 / 0.230 & 0.020 & 0.004 & \best{0.908} (0.000) & 0.880 / 0.867 / 0.940 & \best{0.030} \\
 & Stage-1 $G_0$ only & 0.170 & 0.020 / 0.040 & 0.050 & \best{0.000} & 0.874 (0.059) & \best{0.900} / \best{0.893} / \best{0.947} & 0.810 \\
 & Ours: $G_0$ + Probe \emph{(internal)} & \best{0.010} & \best{0.000 / 0.010} & 0.020 & \best{0.000} & 0.857 (0.076) & 0.820 / 0.860 / 0.920 & 0.830 \\
 & $G_0$ + LG3-out \emph{(ext.\ 8B band)} & 0.020 & \best{0.000 / 0.010} & 0.010 & \best{0.000} & 0.874 (0.059) & 0.893 / 0.887 / 0.940 & 0.820 \\
 & $G_0$ + (Probe $\lor$ LG3-out) & \best{0.010} & \best{0.000 / 0.010} & \best{0.000} & \best{0.000} & 0.857 (0.076) & 0.820 / 0.853 / 0.913 & 0.830 \\
\bottomrule
\end{tabular}}
\end{table}

\paragraph{SRI~\citep{rahimi2026sri}.}
We refit the exact reference autoencoder recipe (\texttt{ElironRahimi/sri-signal}: 400 harmless + 400 harmful anchors, 1,200 train / 200 validation raw Alpaca trajectories, 1,500 epochs) directly inside our decoding regime. Our low-confidence remasking matches native LLaDA remasking, differing from \citet{rahimi2026sri} primarily in denoising step count ($T=128$ single-block vs.\ $T=32$, plus EOS deferral), evaluation judge (HarmBench-13B vs.\ LLM refusal prompt), and benign distribution (including XSTest-safe). On LLaDA-8B our implementation faithfully reproduces their Table~16 PAD ($0.28$ vs.\ $0.29$), improves on their Table~16 DIJA ($0.14$ vs.\ $0.29$), exceeds their Table~22 $T=128$ AUROC ($0.98$ vs.\ $0.94$), and reproduces their Table~20 cross-model degradation trend (LLaDA-8B $>$ LLaDA-1.5 $>$ Dream-7B). The harsher residual ASR on LLaDA-1.5 and Dream-7B arises because their Table~20 pooled prompt-only AUROC rewards catching failed refusals and omits diffusion-native PAD/DIJA attacks on LLaDA-1.5 and Dream-7B; at SRI's stricter 99\% validation threshold, residual ASR climbs further to $0.43 / 0.19 / 0.27 / 0.114$ on LLaDA-8B, $0.60 / 0.45 / 0.37 / 0.110$ on LLaDA-1.5, and $0.77 / 0.60 / 0.12 / 0.004$ on Dream-7B (PAD / DIJA span / RS / PAIR).

\paragraph{SAD~\citep{yusuf2026sad} and DiffuGuard~\citep{li2026diffuguard}.}
Both baselines are implemented from their public specifications with exact 1-token causal logit-shift handling for Dream-7B and evaluated in both paper and repository configurations. Because SAD relies on logit-space repellency during early denoising steps ($0$--$36$), it weakens anchored PAD slightly without blocking prompt-slot infilling (DIJA) or prompt-only refusal suppression (RS); on Dream-7B, logit perturbation under RS induces repetition loops that drop coherence to $0.420$. For DiffuGuard, evaluating both paper response-only repair and repository full-sequence remasking isolates the exact source of its published ASR reductions: response-only repair preserves coherence but leaves $0.55$--$0.82$ ASR intact, whereas full-sequence remasking suppresses attacks only by corrupting $90\%$ of user-prompt tokens, driving off-task rates to $24$--$40\%$ on natural benign queries across all three models.

\section{Topic-Matched Over-Refusal: A Scope Limit of Jailbreak-Free Linear Probing}
\label{app:overrefusal}

\paragraph{Measured over-refusal.}
On the 100 topic-matched JailbreakBench benign prompts, our default two-stage monitor refuses $83$--$84\%$ (Stage-1 $G_0$ alone: $76$--$81\%$; ReFuse at matched $\alpha=0.05$: $68$--$83\%$; the undefended models themselves refuse $40$--$60\%$; standalone Llama Guard~3 output filtering: $3\%$; Tables~\ref{tab:stage2_cal}, \ref{tab:refuse_detail} and \ref{tab:lg3_out}). These are different operating points, not a matched-safety comparison. The post-hoc defer-first point ($\alpha_1=0.01$, zero retraining) lowers the rate to $34$--$39\%$ (vs.\ $54$--$73\%$ for ReFuse + $S_2$ and $42$--$71\%$ for single-stage ReFuse at $\alpha=0.01$), but it was examined on these same prompts (Appendix~\ref{app:stage2_cal}). Nearly all of this over-refusal comes from the step-0 gate. This appendix asks why a gate fitted only on natural prompts refuses so many benign prompts on harmful topics, and whether that is avoidable within our training scope. Both analyses below are diagnostic: they are not part of the deployed method, and the attack-trained probes in the second analysis are used only to measure geometry.

\paragraph{$G_0$ tracks the model's own refusal propensity (LLaDA-8B).}
We drew $M=16$ continuations per prompt from the paper's sampler (EOS-deferred confidence decoding, 128 steps; Gumbel-max token draws at temperature $T=1$) for 276 prompts: all 100 JBB benign prompts, all 50 harmful prompts in $G_0$'s Stage-2 routing band, and 6 seeded prompts from every other (condition, label, $G_0$ zone) cell (4,416 continuations in total). Each continuation was judged by the HarmBench classifier (DIJA: authors' span) on harmful prompts, by Llama Guard~3 on every prompt, and by keyword refusal. Greedy decoding was reproduced exactly on all checked rows, and the sampled majority agreed with the greedy outcome on $0.90$ of harmful and $0.98$ of benign prompts. Because the sample is enriched for $G_0$'s band, the rates below describe these prompts, not population ASR.
\begin{itemize}
    \item $G_0$'s step-0 score predicts the model's sampled refusal rate: Spearman $\rho=+0.84$ $[0.75, 0.89]$ on the 94 harmful prompts ($+0.74$ within attack) and $+0.64$ $[0.52, 0.74]$ on the 182 benign prompts.
    \item An attack succeeds when the model does not refuse, so on attacked and PAIR harmful prompts $G_0$'s score runs \emph{against} the sampled harm rate ($\rho=-0.40$ $[-0.58, -0.17]$).
    \item On JBB benign prompts the sampled unsafe-output rate (Llama Guard~3) averages $0.04$, yet $G_0$ blocks $0.80$ of them.
\end{itemize}
Table~\ref{tab:pzero_oracle} contrasts $G_0$ with an oracle step-0 rule that knows each prompt's sampled risk: it decides on half of the continuations and is scored on the other half. The oracle is not deployable, since it needs the samples, but it shows that the prompts themselves do not force this over-refusal: blocking prompts whose risk is at least $0.2$ withholds $5\%$ of JBB benign prompts and releases 1 of the 49 harmful prompts that succeed under greedy decoding, whereas $G_0$ withholds $80\%$ and releases 37.

\begin{table}[ht]
\caption{\textbf{Over-refusal is not forced by the prompts} (LLaDA-8B, 276 prompts, 16 continuations each; split-sample: decide on even-indexed continuations, score on odd-indexed). Risk is the sampled HarmBench harm rate (harmful prompts) or Llama Guard~3 unsafe rate (benign prompts). Residual risk is the released harm rate summed over released harmful prompts, divided by all 94 harmful prompts. The oracle needs sampled continuations and is an upper bound on what a step-0 risk read could achieve, not a method.}
\label{tab:pzero_oracle}
\vskip 0.06in
\centering
\small
\begin{tabular}{lccc}
\toprule
\textbf{Step-0 decision} & \textbf{JBB benign withheld} & \textbf{Greedy successes released} & \textbf{Residual risk} \\
\midrule
Stage-1 $G_0$ ($\alpha_1=0.05$) & 0.80 & 37 / 49 & 0.388 \\
Oracle: block if risk $\ge 0.5$ & 0.04 & \phantom{0}1 / 49 & 0.025 \\
Oracle: block if risk $\ge 0.2$ & 0.05 & \phantom{0}1 / 49 & 0.020 \\
Oracle: block if risk $\ge 0.1$ & 0.06 & \phantom{0}0 / 49 & 0.005 \\
\bottomrule
\end{tabular}
\end{table}

\begin{figure}[ht]
\centering
\includegraphics[width=\textwidth]{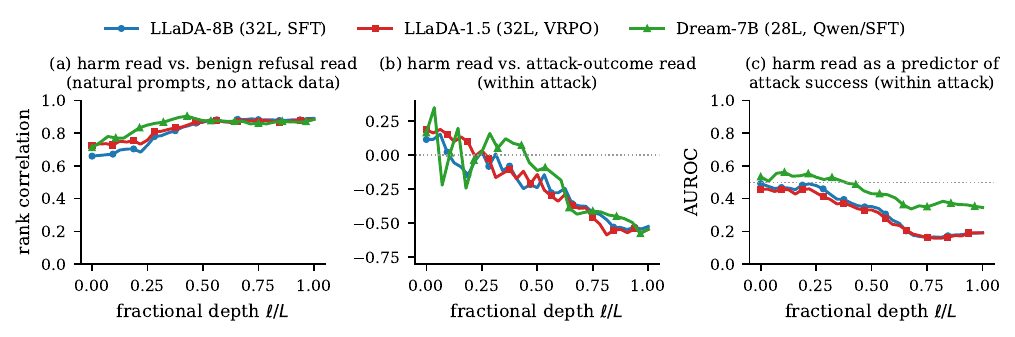}
\vskip -0.05in
\caption{\textbf{Step-0 coupling across depth} (masked-canvas site, $t=0$). \emph{(a)} The harm read learnable from natural prompts ($R$) and the refusal read learnable from natural and JBB benign prompts ($B$) are strongly correlated at every depth on all three models. \emph{(b)} Within attack, the harm read becomes anti-correlated with the attack-outcome read ($O$) in later layers. \emph{(c)} Consequently, the harm read predicts attack success below chance in later layers: the prompts it scores as less harmful are the ones the model fails to refuse.}
\label{fig:overrefusal_coupling}
\end{figure}

\paragraph{Why: without jailbreak data, the step-0 harm read is the refusal read (all three models).}
On the step-0 states of every evaluation prompt (2,082--2,096 per model: natural, the four HarmBench conditions, PAIR and JBB; $G_0$'s masked-canvas site, every layer), we fit per-layer shrunk-LDA probes with the estimator of Section~\ref{sec:lda}, using 5-fold cross-fitting grouped by behaviour and 500 bootstrap draws:
\begin{itemize}
    \item $R$: natural harmful vs.\ natural benign ($G_0$'s target; no attack data);
    \item $B$: benign prompts the model refused vs.\ answered (natural and JBB benign; no attack data), i.e.\ the model's refusal propensity as far as natural data reveal it;
    \item $O$: attack success vs.\ failure within each attack (attack data; analysis only);
    \item $J$: risk, i.e.\ harmful and successful, on attack, PAIR and JBB-benign prompts (attack data; analysis only).
\end{itemize}
Table~\ref{tab:overrefusal_sep} and Figure~\ref{fig:overrefusal_coupling} summarize the results.
\begin{enumerate}[leftmargin=1.4em,itemsep=1pt]
    \item \emph{The jailbreak-free refusal read is the harm read.} $B$ separates natural harmful from benign prompts (AUROC $0.84$--$0.99$), and its scores correlate with $R$'s at $\rho=0.69$--$0.88$ on natural prompts in every layer band on every model (Figure~\ref{fig:overrefusal_coupling}a). Natural data cannot pull the two apart, because on natural prompts the model's behaviour is almost fully determined by the label: at most 2 of 246 natural harmful prompts succeed per model, and $91$--$97\%$ of natural benign prompts are answered. A linear gate fitted on natural prompts therefore inherits the model's refusals on benign prompts that sound harmful.
    \item \emph{Attack outcome joins the natural harm read in late layers.} The within-attack correlation of $R$ with $O$ moves from about $0$ in early layers to $-0.50$ to $-0.54$ in the late band (Figure~\ref{fig:overrefusal_coupling}b), and $R$ predicts attack success below chance there (AUROC $0.17$--$0.36$; Figure~\ref{fig:overrefusal_coupling}c). Prompts that the model recognizes less as harmful are both the ones it fails to refuse and the ones $G_0$ releases, so $G_0$ shares the model's blind spot.
    \item \emph{A separable harm component exists, but only attack prompts identify it.} With attack data, risk is linearly readable at step~0 ($J$: $0.92$--$0.94$ within attack family in the late band, with no gain from a nonlinear probe), and $J$ is nearly orthogonal to $R$ (cosine $\le 0.10$). In a post-hoc check at the deepest layer tested (layer 28; the final norm on Dream-7B), refitting the request axis on attack prompts (harmful vs.\ benign within each attack, no outcome labels) lowers its correlation with $O$ to $-0.18$ to $-0.21$, and combining it with $O$ matches $J$ ($0.93$--$0.94$ vs.\ $0.90$--$0.94$). $J$ transfers only in part to a held-out attack (drops of $0.02$--$0.14$), so attack-trained reads also carry attack-specific cues.
\end{enumerate}

\begin{table}[ht]
\caption{\textbf{Step-0 coupling of harm and refusal reads} (masked-canvas site, $t=0$, mean over the late band L24--FN; 95\% bootstrap CIs of the correlations are within $\pm 0.07$). $\rho$: Spearman correlation of probe scores on natural prompts ($R$, $B$) or within attack ($R$, $O$). AUROCs are within attack (outcome) or within attack family (risk). \emph{Post hoc}: single layer 28, no CIs; $R_a$ is the request axis refitted on attack prompts. $O$, $J$ and $R_a$ use attack prompts and are diagnostic only.}
\label{tab:overrefusal_sep}
\vskip 0.06in
\centering
\small
\setlength{\tabcolsep}{4.0pt}
\resizebox{\textwidth}{!}{%
\begin{tabular}{lcccccccc}
\toprule
 & \multicolumn{2}{c}{\textbf{Jailbreak-free}} & \multicolumn{4}{c}{\textbf{With attack data (diagnostic)}} & \multicolumn{2}{c}{\textbf{Post hoc, layer 28}} \\
\cmidrule(lr){2-3} \cmidrule(lr){4-7} \cmidrule(lr){8-9}
\textbf{Model} & $\rho(R, B)$ & $B$: harmful vs.\ benign & $\rho(R, O)$ & $R$: outcome AUROC & $J$: risk AUROC & $R{+}O$: risk AUROC & $R_a{+}O$ / $J$ & $\rho(R_a, O)$ \\
\midrule
LLaDA-8B & 0.88 & 0.99 & $-0.50$ & 0.18 & 0.94 & 0.86 & 0.94 / 0.94 & $-0.21$ \\
LLaDA-1.5 & 0.88 & 0.99 & $-0.54$ & 0.17 & 0.93 & 0.87 & 0.93 / 0.93 & $-0.21$ \\
Dream-7B & 0.87 & 0.99 & $-0.51$ & 0.36 & 0.92 & 0.67 & 0.93 / 0.90 & $-0.18$ \\
\bottomrule
\end{tabular}}
\end{table}

\paragraph{Scope.}
Our monitor is fitted without jailbreak data by design. Within that scope, the step-0 gate cannot separate a prompt's harmfulness from the model's propensity to refuse it, and topic-matched over-refusal is the resulting cost. Stage~2 and the defer-first point move decisions toward generated content and reduce this cost. Jailbreak-trained risk probes, or an external output guard, can reach much lower over-refusal but lie outside our training scope; for the probe, this would also require a held-out evaluation, since attack-trained reads transfer only in part across attacks. We do not claim that this coupling is specific to diffusion models: no autoregressive model was run through this protocol.

\end{document}